\documentclass{article} 
\usepackage{iclr2027_conference,times}

\usepackage{amsmath,amsfonts,bm}

\def\eqref#1{equation~\ref{#1}}

\def\1{\bm{1}}

\DeclareMathAlphabet{\mathsfit}{\encodingdefault}{\sfdefault}{m}{sl}
\SetMathAlphabet{\mathsfit}{bold}{\encodingdefault}{\sfdefault}{bx}{n}

\usepackage{graphicx}
\usepackage{hyperref}
\usepackage{url}
\usepackage[table]{xcolor}
\usepackage{tabularx}
\usepackage{array}
\usepackage{makecell}
\usepackage{enumitem}

\usepackage{wrapfig}
\usepackage{booktabs}
\definecolor{tabgreen}{HTML}{2CA02C}
\usepackage{appendix}
\usepackage{booktabs,longtable,pdflscape}
\usepackage{caption}
\usepackage{subcaption}

\usepackage{soul}
\sethlcolor{yellow}

\definecolor{lightgreen}{HTML}{C8E6C9} 

\soulregister\cite7
\soulregister\citep7
\soulregister\citet7
\soulregister\ref7
\soulregister\eqref7

\usepackage{xspace}
\newcommand{\VegBench}{\textsc{VegBench}\xspace}
\title{\VegBench: Evaluating the Ecological \\ Resolution of Geospatial Models with \\ Expert Field Surveys}

\author{Lauren E. Gillespie\thanks{Equal contribution.$^{\dagger}$ Equal supervision. \\ Corresponding authors: \texttt{gillespl@umich.edu}, \texttt{esierra@mit.edu}.} \,$^{1,2}$, Elena Sierra$^{*1}$, Kevin Valencia$^2$, Sherrie Wang$^{\dagger1}$, Sara Beery$^{\dagger1}$ \\
$^{1}$Massachusetts Institute of Technology \, $^2$ University of Michigan, Ann Arbor\\
}

\iclrpreprintcopy
\begin{document}

\maketitle

\begin{abstract}

Categorizing ecosystems is an important component of both ecological modeling and conservation decision-making.
We introduce \VegBench, the first geospatial benchmark to focus on how well models recover hierarchical categorization of ecosystems, from coarse groupings (i.e. forest vs. desert) down to fine-scale vegetation types useful for diverse ecological tasks like protecting threatened species and mitigating wildfire.
\VegBench standardizes decades of expert-collected vegetation classification and accuracy assessment field surveys across the state of California for the purposes of geospatial model benchmarking, spanning 43,227 surveys of 359 vegetation alliances. 
We utilize \VegBench to compare modern geoFMs against remote sensing and environmental covariate baselines, and find that even the best current models can capture broad ecological structure but fall short as ecological resolution approaches the fine-grained distinctions required for conservation decision-making. 
\VegBench offers the geospatial AI community a much needed testbed to assess whether and when models capture \textit{ecologically-meaningful} variation. The benchmark and codebase are available at \href{https://vegbench.csail.mit.edu}{vegbench.csail.mit.edu}

\end{abstract}

\section{Introduction}

\begin{figure}[t]
    \centering
    \vspace{10pt}
    \includegraphics[width=0.995\linewidth]{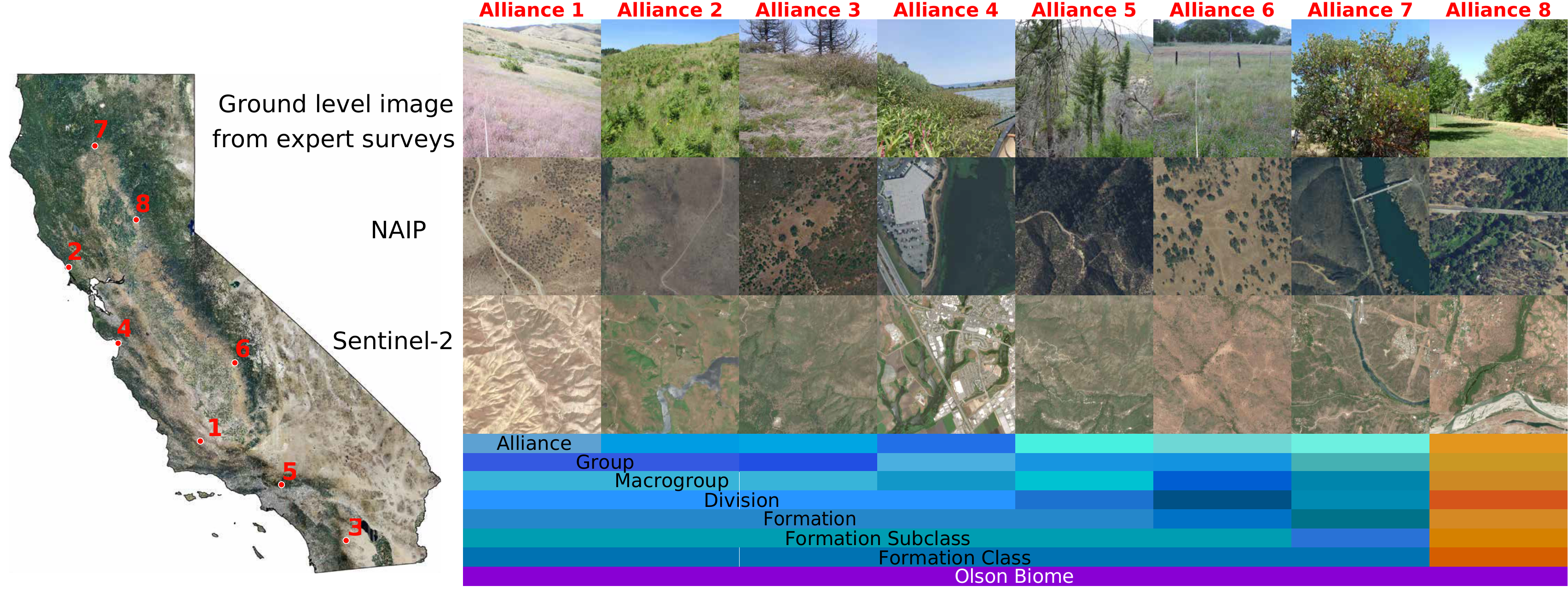}
    \caption{\textbf{Vegetation classification is a unified way of categorizing ecosystems worldwide.} 
    Vegetation classification categorizes ecosystems by their unique vegetation~\citep{clements1920plant}, and is a common tool for delineating areas of high conservation management priority~\citep{cdfw_vegcamp_background}. Vegetation classification is \textbf{(1)} hierarchical, mirroring the tree of life~\citep{faber2025advancing}; \textbf{(2)} fine-scale, reaching tens of thousands of classes~\citep{usnvc2025, eea2021eunis}; and \textbf{(3)} expert-driven, with vegetation types identified and validated on the ground by regional experts~\citep{Sawyer2009MCV}. Most geospatial benchmarks test ecosystem categorization ability using coarse, non-hierarchical classifications like Olson biomes~\citep{olson2001terrestrialecoregions}. }
    \label{fig:motivation}
\end{figure}

From guiding prescribed burns~\citep{finney1998farsite} to delineating endangered species habitat~\citep{cdfg2010fisher}, categorizing ecosystems is an important component of ecological modeling~\citep{thuiller2005niche}, ecosystem management~\citep{rollins2009landfire}, and conservation decision-making~\citep{CDFW_SWAP2025}. 
Many of these tasks require habitats to be characterized to a fine level of spatial and ecological granularity. Within even a single kilometer,
ecosystems may differ substantially in species composition and vegetation structure (Fig. \ref{fig:motivation}, \citet{woodcockFactorScaleRemote1987,cdfw_shared_vision}).
To help standardize complex, fine-scale ecosystem categorization across factors like soil, climate and topography~\citep{faber2014ecoveg}, the ecology community has converged on \textit{vegetation classification} as a systematic framework~\citep{mucina1997classification} (see~\ref{app:terms} for term definitions). 

Vegetation classification involves categorizing local habitats into  \textit{vegetation associations}: recurring groupings of plant species that co-occur under similar environmental conditions~\citep{clements1920plant}. 
Similar to species taxonomy, these vegetation associations are then organized into a \textit{vegetation hierarchy}, spanning from broad macroecological categories like formation classes down to fine-scale communities like \textit{alliances} defined by characteristic species composition and vegetation structure (Fig.~\ref{fig:motivation},~\citet{franklin2012building,jenningsStandardsAssociationsalliances2009a}). 
Vegetation alliances and associations are much more fine-grained than most geospatial classification tasks, e.g. land use land cover (LULC) classification. For example, the U.S. National Vegetation Classification (USNVC) contains over 7,000 vegetation associations and more than 1,500 alliances across the U.S. compared to 13 broad LULC categories (Fig.~\ref{fig:motivation},~\citet{FGDC2008NVCS}).
Expert ecologists collect extensive ground-validated field surveys in order to classify and verify these vegetation alliances, as they are often not possible to confirm to the finest scale visually from remotely sensed imagery (Fig.~\ref{fig:motivation}, ~\citet{Sawyer2009MCV}). These vegetation alliance classifications are then used to develop fine-scale vegetation maps that support a wide range of conservation decisions, from species habitat mapping~\mbox{~\citep{CDFW_RADMAP}} and monitoring~\cite{CDFW_SWAP2025}, to demarcating endangered species habitats and vegetation communities~\citep{marcot2020habitat, CDFW_SensitiveNaturalCommunities2026} (see Appendix~\ref{app:motivation} for additional details).



\begin{table*}[t]
\centering
\caption{\textbf{\VegBench fills a geospatial benchmarking gap} and provides a new ecologically-centered, high-granularity task suite for measuring ecosystem categorization capability.}   
\label{tab:benchmark_comparison}

\footnotesize
\setlength{\tabcolsep}{4.2pt}
\renewcommand{\arraystretch}{1.12}

\begin{tabular}{@{}p{0.35\textwidth}cccccc@{}}
\toprule
\textbf{Benchmark / Evaluation Data}
&
\shortstack{\textbf{Ecosystem}\\\textbf{classification}}
&
\shortstack{\textbf{Hierarchical}\\\textbf{}}
&
\shortstack{\textbf{Ground-validated}\\\textbf{field data}}
&
\shortstack{\textbf{Accuracy}\\\textbf{ assessment}}

\\
\midrule

US Trees~\citep{brown2025alphaearth} & $\times$ & $\times$ & \checkmark & $\times$ \\
PANGAEA~\citep{marsocciPANGAEAGlobalInclusive2025}
    & $\times$ & $\times$ & $\times$ &  $\times$  \\
    
GEO-Bench~\citep{lacoste2023geobench}
    & $\times$ & $\times$ & 2/12 tasks & $\times$  \\

GEO-Bench-2~\citep{simumbaGEOBench2PerformanceCapability2026}
    & $\times$ & 1/19 tasks & 1/19 tasks &  $\times$  \\

Olson Biome~\citep{olson2001terrestrialecoregions}
    & \checkmark & $\times$ & $\times$ & $\times$  \\



\textbf{\VegBench (ours)}
    & \checkmark & \checkmark & \checkmark
     & \checkmark \\

\bottomrule
\end{tabular}
\end{table*}

Models that learn representations of the Earth from large collections of satellite imagery and other geospatial data---often termed Geospatial Foundation Models (geoFMs)---pose a promising avenue to improve the vegetation classification process. GeoFMs are increasingly used as general-purpose covariates for environmental prediction~\citep{klemmerEarthEmbeddingsAIcentric2025,brown2025alphaearth},
and have been applied to species occupancy modeling, habitat classification, and other ecological prediction tasks ~\citep{haucke2025deepoccupancy,si2025continental,kay2026predictive, ishikawa2026assessing}.
However, standard geospatial benchmarks mostly focus on broad LULC classification~\citep{lacoste2023geobench,marsocciPANGAEAGlobalInclusive2025,simumbaGEOBench2PerformanceCapability2026}  or coarse biome prediction~\citep{klemmer2025satclip,sastry2025taxabind,sastry2026prom3e,rao2026measuring, joseph2026continuous},  both of which are insufficient for fully characterizing model capability for fine-grained ecosystem characterization (Table \ref{tab:benchmark_comparison}).
 Furthermore, many geospatial benchmark task evaluation labels are themselves extracted from remote sensing-based models or photointerpreted maps rather than field-collected observations~\citep{stanimirova2023GLaNCE,nassCroplandDataLayer2025,brown2020lcmap}. 
 We need a benchmark that reliably tests whether geoFMs can systematically categorize ecosystems down to fine-scale ecological resolutions.

Here we utilize tens of thousands of standardized, expert-collected field surveys from California's Vegetation Classification and Mapping Program (VegCAMP) to develop \textbf{\VegBench}, the first benchmark that explores the capability horizon of geoFMs and other geospatial and vision models across the full vegetation hierarchy ~\citep{Sawyer2009MCV, CDFW_VegCAMP,CDFW_CNPS2025Protocol,CDFWVegetationSurveyPoints}.
The state of California is a valuable testbed for this challenging task of vegetation classification: it is the most ecologically-diverse in the United States, and has invested more than USD\$10M in the collection and standardization of vegetation data over the last 50 years \citep{ratchfordHistoricInvestmentSurvey2026}, providing the foundation of our curated evaluation.

Our key contributions are:



\begin{itemize}
[nosep]

   \item \textbf{\VegBench: the first large-scale, hierarchical vegetation classification benchmark.} Built from 43,227 expert-collected VegCAMP field surveys across 359 vegetation alliances, \VegBench spans multiple levels of the USNVC hierarchy and includes independently-collected and expert-verified accuracy assessment surveys for ground-validated evaluation.


    \item \textbf{We evaluate a diverse set of models for vegetation classification at varying levels of granularity}. Spanning  geoFMs to simple baselines, we analyze ML model performance across the vegetation hierarchy, plus classifications similar to existing benchmarks.

\item \textbf{We reveal a significant expert-to-geoFM performance gap.} Comparing vegetation classification accuracy to expert maps generated by VegCAMP's vegetation ecologists, we show that ML model performance  falls overwhelmingly short of expert map accuracy.
    

    \item \textbf{We characterize the limits of current geoFMs for fine-scale vegetation classification.} We find that model performance deteriorates at the finest-grained vegetation categories, revealing a substantial gap
    between current geoFM representations and the requirements of operational vegetation classification  and conservation decision-makers' needs.

\end{itemize}

\section{Related Work}

\noindent \textbf{Existing geospatial benchmarks.}
Recent geospatial benchmarks (Table \ref{tab:benchmark_comparison}) have sought to standardize geospatial foundation model evaluation across a broad range of Earth observation tasks ~\citep{lacoste2023geobench,marsocciPANGAEAGlobalInclusive2025, simumbaGEOBench2PerformanceCapability2026}, including land use/land cover, crop classification, segmentation, and in some cases, ecological targets such as tree species or biome classification. 
For example, GEO-Bench and GEO-Bench-2 includes TreeSatAI alongside conventional land cover tasks ~\citep{lacoste2023geobench}, while several geospatial evaluations use Olson biomes as a broad ecosystem target ~\citep{klemmer2025satclip,sastry2025taxabind,sastry2026prom3e,rao2026measuring}. These data vary substantially in how they are produced: some are map products generated from remote sensing-based ML models or photointerpretation ~\citep{stanimirova2023GLaNCE,nassCroplandDataLayer2025,brown2020lcmap}, while other like LUCAS ~\citep{d2020harmonisedLUCAS}, CropHarvest ~\citep{tseng2021cropharvest}, and U.S. Trees~\citep{brown2025alphaearth} use ground-verified data collections for validation. 

\noindent \textbf{Ecological classification and mapping.}
Broad ecoregional frameworks, such as U.S. EPA ecoregions~\citep{omernik2014ecoregions} partition landscapes using recurring combinations of climate,
landform, soils, hydrology, and biota ~\citep{Smith2018}, while the IUCN Global Ecosystem Typology provides a global hierarchy spanning broad functional groups to finer ecosystem types~\citep{keithIUCNGlobalEcosystem2020}. 
Vegetation-focused frameworks such as EcoVeg and the USNVC instead emphasize plant-community composition and structure~\citep{faber2018ecoveg,baldwin2019canadian}.
Regional systems including South Africa's National Vegetation Map and Europe's Nature Information System (EUNIS) similarly provide standardized ecological units for biodiversity assessment and conservation planning~\citep{dayaram2019vegetation,chytry2020eunis}. Operational mapping programs such as LANDFIRE, CALVEG, and CWHR (see Appendix \mbox{~\ref{app:terms}} for acronym definitions) translate related ecological concepts into spatial products used for vegetation, wildlife, and wildfire
management~\citep{rollins2009landfire,usfus_calveg,CDFW_CWHR}. While some attempts at geoFM-based habitat and biome mapping have recently emerged \citep{si2025continental, joseph2026continuous}, the field data that underpin these efforts are broadly underutilized in geospatial benchmarking.

\noindent \textbf{Ecological prediction with geospatial representations.}
Ecological modelers are increasingly utilizing geoFM embeddings for species distribution, biodiversity, and habitat classification ~\citep{gillespie2024deepbiosphere,haucke2025deepoccupancy,huynh2024crisp,si2025continental,kay2026predictive}.
Remote sensing research has long emphasized that the appropriate spatial resolution depends on the structure and scale of the ecological phenomenon being mapped ~\citep{woodcockFactorScaleRemote1987}, and that richer spectral and multi-seasonal observations can improve discrimination among vegetation types~\citep{stumpf2017vegetation}. At broader spatial scales, combining remotely sensed observations with climatic, topographic, and edaphic information can further improve fine-grained habitat mapping ~\citep{si-moussiEUNISHabitatMaps2025,leblanc2025mapping}. However, systematic understanding of which ecological signals are retained in learned geospatial representations remains limited~\citep{joseph2026continuous}.
This is particularly relevant for hierarchical vegetation classification, whose finest levels distinguish communities using floristic composition and local ecological context ~\citep{FGDC2008NVCS,jenningsStandardsAssociationsalliances2009a,Sawyer2009MCV}. Such classes exhibit substantial within-class heterogeneity and limited spectral separability, making vegetation classification a challenging  task that is still valuable for conservation~\citep{triepke2008mapping,clark2018mapping,clark2020comparison,stumpf2017vegetation}. 

\noindent \textbf{Fine-grained ecological prediction with deep learning.} Beyond geoFMs, deep learning has been applied to fine-grained ecological classification in a variety of settings. Large language models have been used to predict hierarchical European Nature Information System (EUNIS) habitat types from species composition checklists derived from vegetation plots across central Europe~\mbox{\citep{leblanc2025syntax}}. Separately, computer vision has been used to classify UK Habitat Classification (UKHab) types across the UKHab hierarchy using ground-level imagery derived from expert surveys~\mbox{\citep{shi2026habitat}}, map coastal dune habitats in a regional park in Italy where increasing spatial resolution increased performance~\mbox{\citep{pafumi2026dunes}}, and estimate species composition in central Italian forests using high-resolution UAV imagery~\mbox{\citep{nepi2025uav}}. These results suggest that richer inputs---such as high-resolution UAV and ground-level imagery---provide additional ecological context that can improve fine-grained vegetation classification, and are a promising direction of future work for \mbox{\VegBench}.

\section{The \VegBench Benchmark}


\subsection{Benchmark Design}

\begin{figure}[h]
    \centering
    \includegraphics[width=0.995\linewidth]{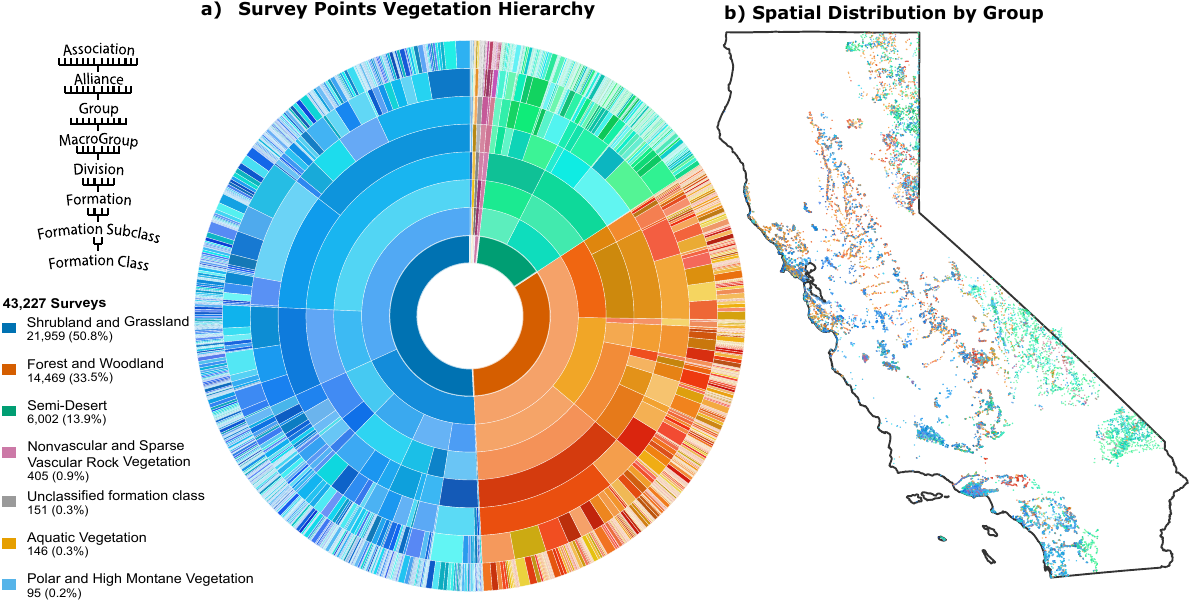}
    \caption{\textbf{\VegBench leverages vegetation classification and field survey data  to evaluate how well geospatial representations capture fine-grained vegetation communities across California.} \VegBench uses 43,227 expert field surveys 
    collected across California between 1978 and 2023, labeled at up to eight levels of the U.S. National Vegetation Classification: 6 formation classes, 10 formation subclasses, 17 formations, 22 divisions, 41 macrogroups, 85 groups, 359 alliances, plus 1,659 associations for 34,192 surveys. \textbf{a)} Survey counts by vegetation category colored iteratively across the vegetation hierarchy are shown in a donut plot on the left; \textbf{b)}
    vegetation survey locations colored by group are plotted across California on the right.}
\label{fig:data}
\end{figure}

\noindent \textbf{Vegetation hierarchy.}
Vegetation types in \VegBench follow the USNVC v2 hierarchical classification ~\citep{FGDC2008NVCS,franklin2012building}. The USNVC defines separate hierarchies for \textit{natural vegetation} (e.g. Aspen grove) versus \textit{cultural vegetation} (e.g. agricultural land; see Appendix \mbox{\ref{app:terms}} for definitions). \mbox{\VegBench} only focuses on natural vegetation as implemented by VegCAMP and the \textit{Manual of California Vegetation} ~\citep{Sawyer2009MCV}. This vegetation hierarchy defines eight levels in three broad groups (Fig.~\ref{fig:data}, examples in Fig.~\ref{fig:motivation}). The coarsest three categories are based on dominant growth forms and global macroecological drivers (Formation Class $\rightarrow$ Formation Subclass $\rightarrow$ Formation). The next three categories are based on dominant vegetation growth forms and regional meso-ecological drivers (Division $\rightarrow$ Macrogroup $\rightarrow$ Group). Finally, the finest categories are based on floristics, diagnostic species, and local environmental conditions (Alliance $\rightarrow$ Association). In \VegBench, we use alliance as the primary vegetation hierarchy  prediction target since alliance is the finest level of the hierarchy where the majority of VegCAMP surveys are fully annotated.

\noindent \textbf{Field survey data.}
In partnership with the California Native Plant Society (CNPS), \VegBench is built from vegetation surveys collected by the state of California's VegCAMP program~\citep{CDFW_VegCAMP, CDFWVegetationSurveyPoints}. VegCAMP is an ongoing vegetation mapping program that surveys and maps vegetation communities across California ~\citep{CDFW_CNPS2025Protocol}. Surveys are organized into VegCAMP projects, corresponding to vegetation classification and mapping efforts conducted over defined study areas.
Vegetation labels and classification practices have changed over the history of VegCAMP. To construct a consistent benchmark, we use \textit{A Manual of California Vegetation Online} (MCV) ~\citep{CNPS_MCVOnline} 
to align historical vegetation survey alliance and association classifications ~\citep{jenningsStandardsAssociationsalliances2009a} using the most recent publicly available vegetation hierarchy (see Appendix~\ref{app:survey-cleaning}). We additionally crosswalk these labels to the CWHR~\citep{mayer1988cwhr}, CALVEG~\citep{usfus_calveg}, and WHR13 habitat classification systems  (\citet{CALFIRE_WHR13}, see Appendix~\ref{app:terms} for acronym definitions). After label harmonization and quality filtering, we retain surveys with a valid survey date, a nonempty cleaned alliance label, and spatial coordinates.
The resulting benchmark contains 43,227 surveys from 1978 to 2023 across California (Fig.~\ref{fig:data}).



\noindent \textbf{Spatial scale and comparison to other geoFM benchmarks.} \mbox{\VegBench} focuses on the state of California, which spans $\sim$424,000 km$^2$ and encompasses diverse ecosystems from coastal wetlands to deserts, grasslands, and montane forests.
\mbox{\VegBench}'s 43,227 vegetation surveys are comparable to than many existing related geospatial benchmark tasks, which frequently focus on individual regions or countries. For example, GEO-Bench and GEO-Bench-2 have no classification task with more than 20,000 training samples, while PANGAEA includes BioMassters (7820/869/2773 train/val/test samples from Finland)~\citep{marsocciPANGAEAGlobalInclusive2025}.

\noindent \textbf{Benchmark splits.} \label{sec:aa}
We have two test partitions in \mbox{\VegBench}: the \emph{accuracy assessment} partition and the \emph{spatially stratified} partition (see Appendix~\ref{app:split}). For the \textbf{accuracy assessment partition}, we  use accuracy assessment surveys collected after the initial vegetation classification effort. These independently-collected surveys are used by VegCAMP to evaluate draft expert vegetation maps \citep{CDFW2022SCVStandards}, and allow for direct comparison of geospatial models to expert maps. For this partition, we reserve all accuracy assessment surveys for testing. To report the accuracy of these expert maps on \mbox{\VegBench}, if an expert map overlaps a test survey, then we impute that expert map's alliance as the expert classification for that vegetation survey (see Appendix~\ref{app:survey-cleaning-maps} for details). This way geospatial models can be evaluated against expert maps using the same unseen surveys.

For the \textbf{spatially stratified test partition}, we sort all remaining surveys into spatial groups, where surveys $<$4.752km apart belong to the same group, then assign each group entirely to either the train, test, or validation partition. We use a 4.752 km distance threshold, determined by the largest imagery tiles used in our evaluation, to ensure that no training survey falls within the remote sensing imagery tile centered on a test survey (see Sec.~\ref{sec:models}).
To assign these grouped surveys to partitions, we optimize for a 70\%/15\%/15\% train/test/validation split across three objectives: (1) all surveys in the dataset, (2) surveys within each vegetation mapping project, and (3) surveys of each vegetation alliance within each project. These objectives help balance the overall size of partitions while ensuring that individual projects and vegetation alliances are represented across training, validation, and test. We additionally exclude remaining training surveys within 47.52 m of accuracy assessment surveys.
This results in 24,137 training points, 4,627 validation points, 4,578 stratified test points, and 9,885 accuracy assessment test points, 4,429 of which have expert map annotations (Table \ref{tab:hierarchy-shared-train-test-classes}).


\subsection{Evaluated Models}\label{sec:models}


\textbf{Foundation Models.} We evaluate a broad set of geoFM  and remote sensing-based vision foundation model embeddings using linear probes~(see Appendix~\ref{sec:probe}). Specifically, we test AlphaEarth ~\citep{brown2025alphaearth}, OlmoEarth v1.3 ~\citep{tseng2026olmoearth}, TESSERA v1 ~\citep{feng2026tessera}, Prithvi v2 ~\citep{szwarcman2025prithvi}, CLAY ~\citep{clay2023}, SatCLIP ~\citep{klemmer2025satclip}, DINOv3 and DINOv3-Sat ~\citep{simeoni2025dinov3}, TaxaBind ~\citep{sastry2025taxabind}, ProM3E ~\citep{sastry2026prom3e}, CRISP ~\citep{huynh2024crisp}, and Deepbiosphere ~\citep{gillespie2024deepbiosphere}. Model-specific input pre-processing and embedding extraction procedures are described in Appendix~\ref{sec:geofms}.

\textbf{Baselines.} We compare these representations against several standard computer vision baselines, including a ResNet-50 ~\citep{he2016resnet} and ViT-L/16 ~\citep{dosovitskiy2020ViT16} trained solely on vegetation surveys (see Appendix~\ref{sec:sup_tune}), linear probes fit with center-pixel values from Landsat, Sentinel-2, and NAIP data, and linear probes fit with MOSAIKS features, a fixed random convolutional feature representation derived from NAIP imagery~(\cite{rolf2021MOSAIKS}, see Appendix~\ref{sec:mosaiks}). We additionally evaluate with linear probes fit directly on hand-designed features chosen by experts (see Appendix \ref{sec:baselines} for additional details), including 21 LiDAR-derived structural features from the NASA WERK program~\citep{nasa_werk_lidar_30m_2026}, 40 different soil properties from POLARIS~\citep{chaney2019polaris}, and simple geographic baselines using latitude/longitude, and latitude/longitude plus elevation~\citep{copernicus_dem_glo30}. 

The geoFMs and remote sensing imagery-based models we evaluate require diverse remote sensing input sources (Appendix Table \mbox{\ref{tab:model_data_sources}} and Appendix \mbox{\ref{app:remote-sensing}}), many of which do not cover the full 1978--2023 survey period (e.g. Sentinel-2 imagery is available only starting in 2017). To test the effect of temporal co-registration strategies on~\mbox{\VegBench} accuracy, we evaluate geoFM performance across three different temporal co-registration strategies: \emph{2017+ co-registered} where surveys collected in 2017 and onward are temporally co-registered with the nearest remote sensing imagery in time for our geoFMs; \textit{all fixed} where all surveys from the entire 1978--2023 survey period are co-registered to remote sensing imagery closest to June 15, 2018 regardless of the date the survey was collected; and \emph{2017+ fixed} where surveys collected in 2017 and onward are also co-registered to remote sensing imagery closest to June 15, 2018 (details in Appendix~\ref{app:temp_align}). We ablated these different temporal co-registration strategies~(see Appendix~\ref{sec:coregisteredresults} and~\ref{sec:coreg2results}, Figs.~\ref{fig:coregistered} and~\ref{fig:coregistered2}) and saw that increasing the number of vegetation surveys used for training has a larger and more consistent positive impact on geoFM performance than how the survey and imagery data were co-registered. Therefore, in all subsequent analyses we use the \textit{all fixed} co-registration strategy.

\textbf{California Expert Maps.} We also evaluate against vegetation maps produced through VegCAMP's Survey of California Vegetation (SCV) workflow~\citep{CDFW2022SCVStandards}. These maps typically are created through an expert-in-the-loop process in which vegetation ecologists use high resolution aerial imagery (usually NAIP) and environmental data to draw alliance-level vegetation polygons through a process called photointepretation. Initial field vegetation surveys inform the vegetation classification key used for photointerpretation, and determine what alliances are distinguishable---and therefore mappable---from aerial imagery. Mapping from aerial imagery is inherently more difficult and error-prone than ground-level surveys. Therefore, to quantify the error in the mapping process, the draft maps are assessed with the independently-collected accuracy assessment surveys (see~\ref{sec:aa}, benchmark splits). Identified classification errors in draft maps are sometimes corrected prior to finalization and publication, but accuracy changes are often marginal (see \ref{sec:draftvspub}, Fig. \ref{fig:expert-draft-published}).  

\subsection{Tasks \& Metrics}
\label{sec:metrics}

We evaluate each representation for multiclass classification at each level of the vegetation hierarchy, as well as the additional targets CWHR, CALVEG, and WHR13 for direct comparison to common LULC geospatial benchmark tasks (see \ref{sec:lulc}, Fig. \ref{fig:othertargets}). For embedding-based models, we fit a simple logistic regression to the set of categories at the hierarchy level of interest. We compare with other classification strategies in Appendix Section \ref{sec:classifier}. When evaluating performance we only consider test points with vegetation classes present in the training set (see Table \ref{tab:hierarchy-shared-train-test-classes}).
We report: 

\textbf{(1) Accuracy and (2) balanced accuracy (mean per-class recall)}, which capture complementary views of classification performance. Accuracy provides the most direct and interpretable measure of how often a model predicts the correct vegetation type. However, vegetation types in \mbox{\VegBench} are long-tailed across the vegetation hierarchy, so standard accuracy can be disproportionately influenced by more common vegetation types. Thus, we also report balanced accuracy, which averages recall equally across classes. 
Since the accuracy of every class contributes equally to balanced accuracy regardless of its number of surveys, balanced accuracy is skewed towards the performance of rarer classes for a long-tailed tasks like \mbox{\VegBench}. Macro-F1 results are additionally reported in Fig.~\mbox{\ref{fig:hierarchy-f1}}, and overall strongly agree with balanced accuracy results~(see Appendix~\ref{app:macro-f1}). When analyzing performance on individual vegetation types, we report per-class recall.

Lastly, we use \textbf{(3) hierarchical accuracy} metric to give partial credit to predictions that are incorrect at the alliance level but remain correct at a coarser level of the hierarchy. We report hierarchical accuracy after the procedure used by VegCAMP to assess expert vegetation maps ~\citep{menkeNorthernSierraNevada}: for a given survey predicting the correct alliance scores 5/5, while the correct group scores 4/5, the correct macrogroup scores 3/5, correct division scores 2/5, and correct formation scores 1/5.

\section{Results}

\begin{figure}[t]
    \centering
    \includegraphics[width=.995\linewidth]{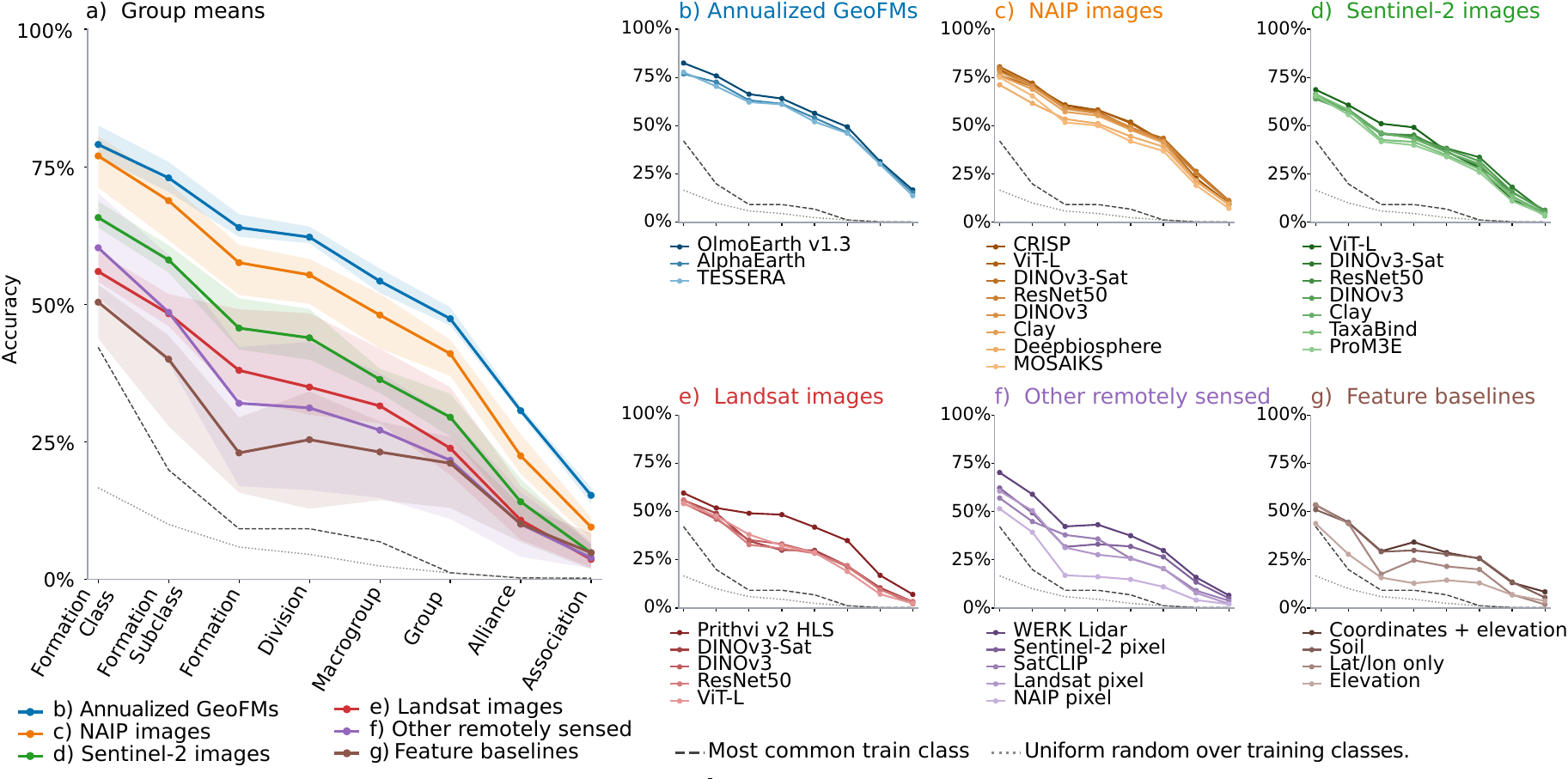}
    \caption{\textbf{Performance decreases with increasing ecological granularity.} \textbf{a)} Average accuracy across eight levels of the vegetation hierarchy on the stratified test set by sensor modality, with intervals denoting minimum and maximum performance for models of each category. 
    \textbf{b-g)} Individual models within each model type, ordered by mean performance across hierarchy levels.}
    \label{fig:hierarchy}
\end{figure}
We group models based on the information available to them: \textbf{(1)} geoFMs that utilize remote sensing imagery to create annualized embeddings
(OlmoEarth v1.3, AlphaEarth, and TESSERA); \textbf{(2)} single-image models that use high-resolution aerial NAIP imagery to generate embeddings; \textbf{(3)} models that use single-image Sentinel-2 imagery; \textbf{(4)} models that use single- or multi-image Landsat or HLS imagery; \textbf{(5)} other remotely sensed baselines, including raw remotely-sensed spectral and structural features; and \textbf{(6)} feature-engineered baselines based on geographic and environmental covariates.

\noindent \textbf{How does model performance change across ecological granularity?}
Across all models and sensor modalities, performance decreases as label resolution goes from coarse formation classes to fine alliances and associations (Fig. \ref{fig:hierarchy}a). Within sensor groups (Fig. \ref{fig:hierarchy}b-g), performance clusters tightly, while across sensor groups annualized geoFMs (1) and models using NAIP imagery (2) tend to strongly outperform other approaches. However, as class granularity increases, this gap closes, with Sentinel-2 and Landsat-based embeddings converging to the performance of simple feature baselines.
These broad trends also hold for balanced accuracy (Fig.~\ref{fig:hierarchy-balanced}), with models performing better on common and worse on rare classes across the hierarchy and across vegetation survey types~(Fig.~\ref{fig:surveytype}). For additional ablations see Appendix Section \ref{app:extendedresults}.

\begin{figure}[t]
    \centering
    \includegraphics[width=0.995\linewidth]{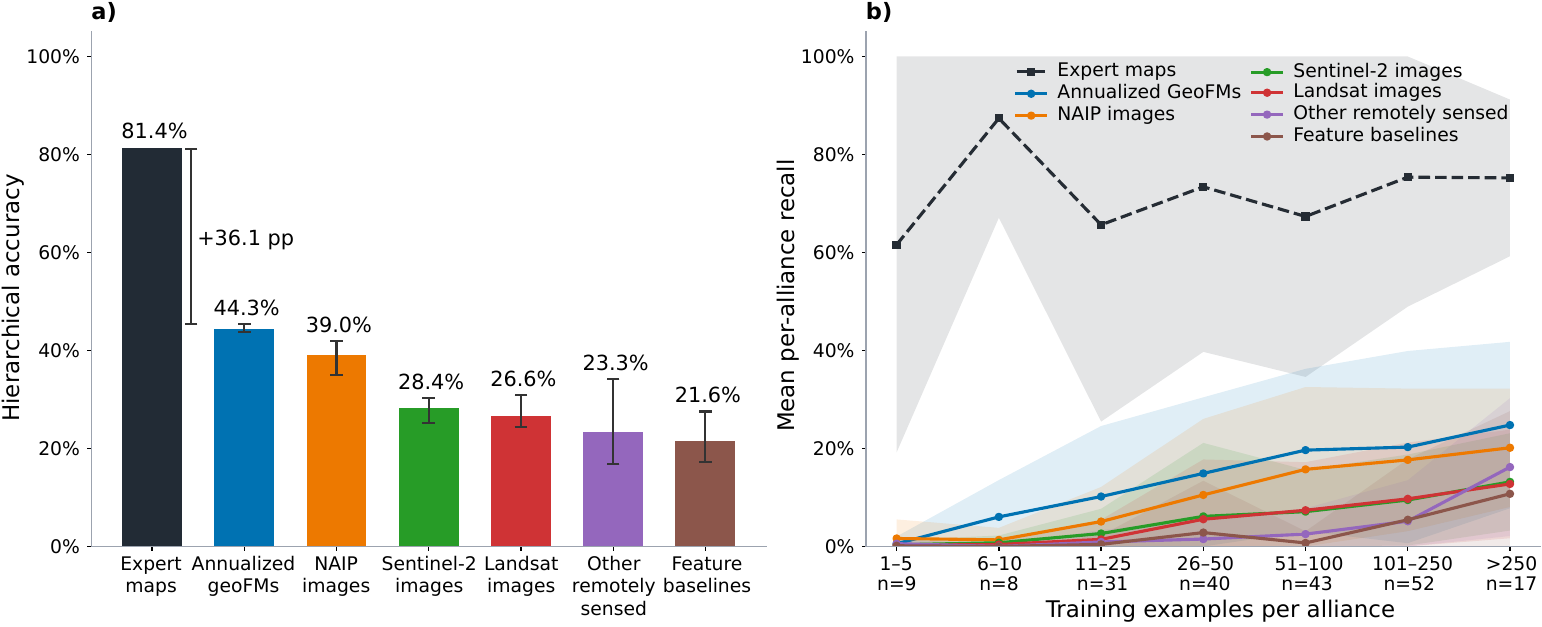}
    \caption{\textbf{GeoFM performance is far below expert maps for predicting vegetation alliance.} \textbf{a)} Hierarchical accuracy for accuracy assessment surveys that overlap expert map polygons. Bars are mean across geoFM groupings with whiskers for highest and lowest model performance on the accuracy assessment test set. \textbf{b)} Mean per-alliance recall on the accuracy assessment test binned by number of training examples; shaded region indicates standard deviation across binned alliances.}
    \label{fig:expert}
\end{figure}

\noindent \textbf{How do geoFMs compare to operational vegetation products?}
On the independently collected accuracy assessment surveys, published vegetation maps
are significantly better than all tested models (+36.1\% published map hierarchical accuracy compared to OlmoEarth, Fig.~\ref{fig:expert}a). 
We explore this in more detail in the VegCAMP project from Southern Sierra Nevada Foothills ~\citep{reyes2022vegetation}, which reported both initial map performance on accuracy assessment surveys and performance after experts manually updated these maps post-assessment. This allows us to analyze the performance impact of expert iteration, which improved map accuracy by 5.1\%~(Fig.~\ref{fig:expert-draft-published}). 
Expert map performance is also consistently high even for rare alliances with little evaluation data (Fig. \ref{fig:alliance-scaling-laws}a). In contrast, geoFM performance increases as data availability increases (Fig.~\ref{fig:expert}b), 
with a linear extrapolation suggesting that annualized geoFMs would need 1,154--1,326 training surveys per alliance to reach expert map performance (Fig.~\ref{fig:alliance-scaling-laws}b--c). 

{
\begin{figure}[t]
    \centering
    \includegraphics[width=0.995\linewidth]{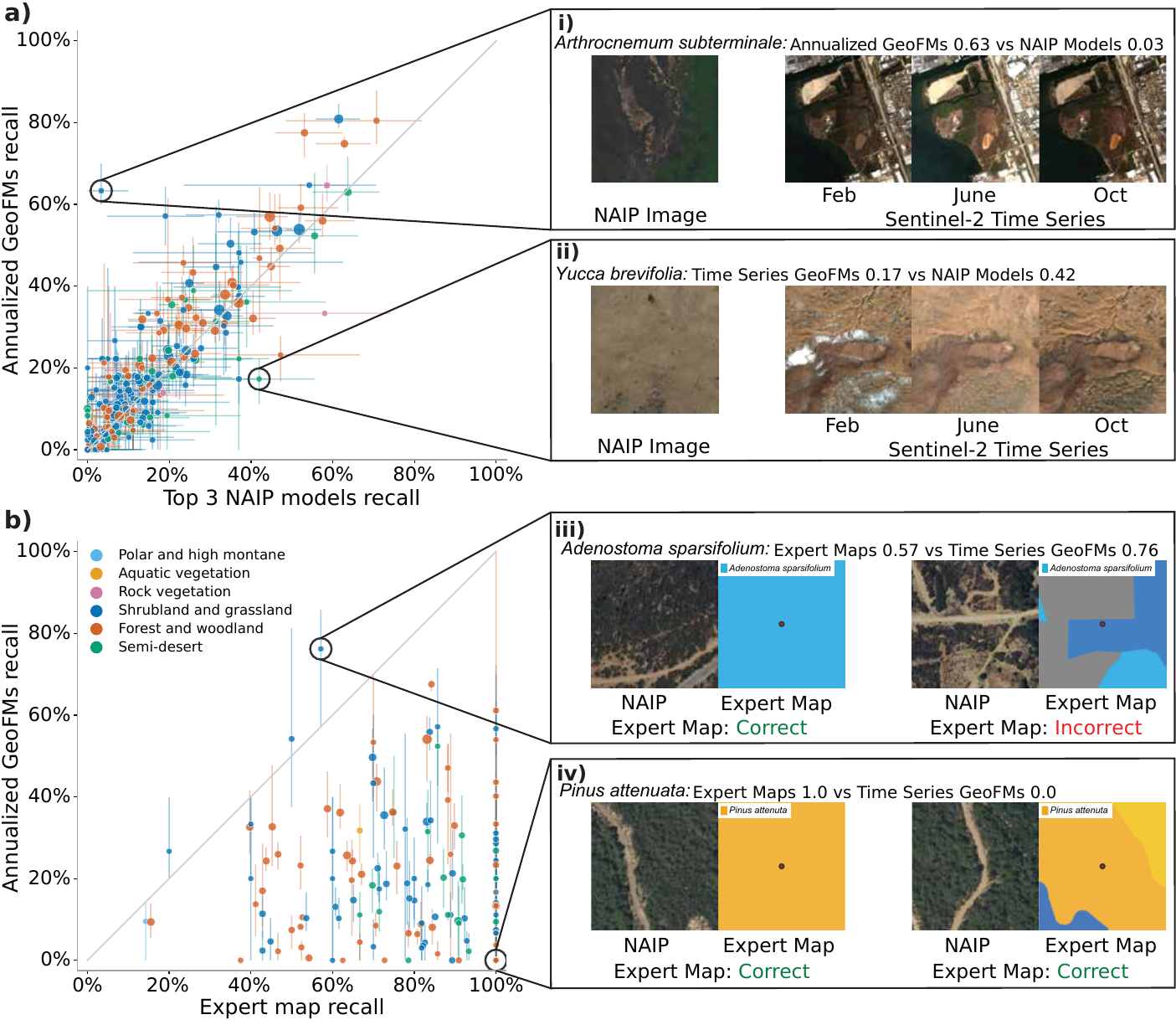}
    \caption{\textbf{a) Where annualized geoFMs and NAIP image models differ most.} The parish's glasswort patches alliance (\textit{Arthrocnemum subterminale}) (i) is one example where annualized geoFMs outperform NAIP image models, while the joshua tree woodland alliance (\textit{Yucca brevifolia}) (ii) is one example where top 3 NAIP image models (DINOv3-Sat, ResNet50, and CRISP) outperform annualized geoFMs. \textbf{b)  Where geoFMs succeed and fail relative to expert maps.} The reshank chaparral (\textit{Adenostoma sparsifolium}) (iii) is one example where annualized geoFMs outperform expert maps, while the knobcone pine forest and woodland alliance (\textit{Pinus attenuata}) (iv) is one example where expert maps outperform annualized geoFMs. Panel a) pools both test sets (234 alliances with $\geq$5 test surveys); panel b) uses accuracy assessment surveys from vegetation mapping projects with expert maps (135 alliances). Red dot = survey location.}
    \vspace{-20pt}
    \label{fig:successfail}
    
\end{figure}
\noindent \textbf{What drives geoFM success and failure?}
Two key traits predominantly drive geoFM performance across \VegBench: (1) whether embeddings are an \textit{aggregated across time} and (2) whether models use \textit{high-resolution imagery}  when making predictions. Aggregating embeddings across a temporal window appears to broadly improve performance across the vegetation hierarchy regardless of evaluation metric, following~\citep{feng2026tessera} that aggregation helps stabilize and smooth embeddings across sensor artifacts. Temporal aggregation also appears to help with certain vegetation types whose local environment exhibits seasonal changes, such as the coastal salt marshes where Parish's glasswort is found~(Fig.~\ref{fig:successfail}ai). Seasonal differences in high tide levels are apparent between the winter (Feb.) and summer (June) Sentinel-2 observations, 
but hard to tell apart from high-resolution imagery taken only during the summer (NAIP image). 

However, the coarser resolution of the Sentinel-2 and Landsat satellite image tiles used by these annualized geoFMs can lead to challenges when nearby vegetation alliances have very similar morphologies (Fig.~\ref{fig:successfail}biv). Annualized geoFMs can struggle when related species like knobcone pine and Douglas fir cluster within a given satellite tile, while expert mappers excel at delineating these pines from nearby evergreen vegetation (Fig.~\ref{fig:successfail}biv, expert map). However, the photointerpretation process of expert maps can sometimes be imprecise and  blur boundaries between vegetation classes, leading to better performance by geoFMs for certain alliances like Redshank chaparral (Fig.~\ref{fig:successfail}biii). Interestingly, vegetation stand purity within a given radius of a survey appears to be less important for annualized geoFMs, while strongly influencing other models (\ref{sec:pixelpurityresults}, Fig. \ref{fig:pixelpurity}).

In contrast, access to high-resolution imagery exclusively improves performance over medium-resolution imagery models (\ref{sec:sensorresults}, Fig. \ref{fig:sensor-ablation}). However, in comparison to temporal embedding aggregation, high-resolution imagery improves performance sometimes, but not always (Fig.~\ref{fig:successfail}a). For sparse vegetation made up of widely-spaced, easy-to-see individuals like joshua trees (Fig.~\ref{fig:successfail}aii), individual trees are visible in the high spatial resolution NAIP imagery, but are apparently are too small to see in Sentinel-2 imagery. When controlling for model architecture and training strategy, the performance advantage of higher spatial resolution NAIP data is even more apparent, with performance often dropping by half or more when going from 0.6 m-resolution NAIP data to 10m- and 30m-resolution  Sentinel-2 and Landsat data~(Fig.~\ref{fig:sensor-ablation}). The only outlier is the simple baseline of training on raw reflectance values at the pixel centered over a survey, where the few number of bands and high spatial resolution of NAIP imagery becomes a disadvantage.
}

\section{Discussion}

\noindent \textbf{What current geoFMs capture.}
Across every model family, vegetation classification performance falls steadily as labels move from broad formation classes to alliances and associations (Fig.~\ref{fig:hierarchy}). Strong accuracy on coarse ecological categories therefore does not imply that a representation encodes the structural distinctions necessary to define vegetation communities. At the finest levels, embeddings from many models---especially those generated with medium-resolution imagery data---perform no better than simple geographic and environmental baselines, suggesting that much of the signal they capture is currently location rather than vegetation.
Evaluating only coarse biome or land-cover classification would miss this gap entirely, and most existing geospatial benchmarks do.



\noindent \textbf{Where gaps for geoFMs remain.}
Aggregating imagery through time and using sub-meter imagery appears to improve vegetation classification performance in complementary ways, but no prominent geoFM combines both. Time series embeddings can recover vegetation easily distinguished by phenology, such as deciduous oak woodland, while high-resolution images disambiguate vegetation defined by fine structure, such as sparse desert shrubs (Fig.~\ref{fig:successfail}). In contrast, access to sub-meter imagery significantly improves performance in essentially all cases when controlling for architecture and training strategy~(Fig.~\ref{fig:sensor-ablation}). Notably, NAIP is the same imagery expert mappers interpret to build their maps, indicating that the information needed for fine-grained mapping is often present in NAIP imagery but not fully leveraged by current models. Rare vegetation alliances also remain an open problem: below $\sim10$ training examples even the strongest representations approach zero accuracy per-alliance~(Fig.~\ref{fig:expert}b), and no model family consistently succeeds on these alliances. Unlike geoFMs, expert maps can manage to reach high accuracy even for some of the rarest vegetation alliances~(Fig.~\ref{sec:vegscalinglaws}a). Additionally, at high ecological granularity, LiDAR-based baselines (NASA WERK LiDAR, Fig.~\ref{fig:hierarchy}) perform competitively with many more complex models, suggesting that the structural information LiDAR provides is helpful but underutilized by current geoFMs.


\noindent \textbf{What operational vegetation mapping suggests.}
Currently, expert vegetation maps are far more accurate than any geospatial model, and their accuracy is often independent of an alliance’s frequency in the training data~(Fig.~\ref{fig:expert}b). In contrast, geoFM accuracy improves substantially with the number of labeled examples. Extrapolating this trend linearly, geoFMs would need nearly 1,000 surveys per-alliance to match expert maps (Fig.~\ref{fig:alliance-scaling-laws}b--c), several times more than even the most common alliances have today. Also, at roughly \$1,000 per survey~\citep{ratchfordHistoricInvestmentSurvey2026}, closing the gap through data collection alone would cost upwards of USD\$300 million. The high accuracy of expert vegetation maps---especially on rare classes--- suggests that mirroring expert vegetation mapmaking procedures in geoFM training could be a fruitful research direction for the community. These procedures include combining high-resolution imagery with field knowledge, ground level images, classification keys, and ancillary environmental data, plus assigning a coarser category when an alliance cannot be resolved. Representations that fuse spatial and temporal signals, incorporate ground-level imagery, use natural text descriptions, or  incorporate uncertainty (e.g., predict a coarser hierarchy level when alliance is unclear) are promising directions \VegBench can evaluate.

\textbf{Expanding \VegBench to broader geographies.}
The vegetation classification and field surveys underpinning \VegBench have been collected in places well beyond California, including all of Europe~\citep{chytry2020eunis} and South Africa~\citep{dayaram2019vegetation}. Our benchmark provides a scalable path toward expanding \VegBench globally to incorporate additional geographies and ecological communities through this global, unified vegetation hierarchy~\citep{keithIUCNGlobalEcosystem2020}.


\noindent \textbf{Limitations.}
\VegBench is restricted to California and to a single---though widely adopted---hierarchical vegetation classification, so absolute performance may not transfer to other regions or classification systems. The field surveys were collected to build and validate vegetation maps rather than to evaluate learned representations, and the underlying vegetation projects differ in their sampling design, era, and mapping methods. Survey locations are also not a uniformly random sample of California. 
Following how vegetation maps are built and validated, \mbox{\VegBench} evaluates classification within mapping projects rather than evaluating transfer under large spatial distribution shift, a different task that could be an important future expansion of \mbox{\VegBench}. Accuracy does decline with distance from training to test surveys of the same alliance~(Appendix~\mbox{\ref{app:distance}}, Figure~\ref{fig:dist-acc}). Accuracy assessment surveys are also currently available for only 18 of VegCAMP's 122 projects, so many rare vegetation alliances are only evaluated on the stratified test set. As the state completes accuracy assessments for all mapped projects~\mbox{\citep{ratchfordHistoricInvestmentSurvey2026}}, these can be added to \mbox{\VegBench}. Finally, we also only evaluate frozen embeddings for the evaluations geoFMs with no fine-tuning considered. 

\noindent \textbf{Conclusion.}
\VegBench evaluates geospatial representations across an ecologically-relevant hierarchy using expert field surveys. Current representations capture broad ecological structure but fall far short of the fine-grained distinctions required for operational vegetation mapping, with large gaps remaining for rare, structurally, and phenologically distinctive communities. By making ecological resolution measurable, \VegBench provides a testbed for developing geospatial models that can support the vegetation mapping conservationists and land managers need. 

\subsection{Acknowledgments}
We first would like to thank the countless volunteers, field staff, and researchers who have collected data for and contributed to VegCAMP. We further would like to thank Rachelle Boul, Rosie Yacoub, Julie Evens, and Kendra Sikes for their discussion and guidance. We also thank Burak Ekim, Timm Haucke, Viki Mancoridis, and Hannah Grauer for their comments. This research was funded by the MIT METEOR Postdoctoral Fellowship (L.E., S.B., S.W.), the GEM Fellowship (E.S.), the MIT-IBM Computing Research Lab (E.S. \& S.B.), AI2050 Early Career Fellowship (S.B.), NSF CAREER Grant (Award No. 2441060) (S.B.), the NSF and NSERC AI Biodiversity Change Global Center (NSF Award No. 2330423 and NSERC Award No. 585136) (S.B.), andthe MIT-Google Program for Computing Innovation (S.B.).

\subsection*{AI use statement}

In this work, we used generative AI tools for:
\begin{itemize}
\item Implementing the research methods.
\item Cleaning datasets or changing their format.
\item Analyzing qualitative data or identifying themes.
\item Interpreting research findings.
\end{itemize}

We have not used generative AI tools for 
\begin{itemize}
    \item Developing theoretical models or conceptual frameworks.
    \item Developing or refining research hypotheses.
\item Designing research methods or experiments, or giving feedback on them.
\end{itemize}

Producing synthetic datasets, formulating mathematical statements or conjectures, supplying essential steps or ideas for mathematical proofs, writing proofs, and translating material are not applicable to this work.

Additionally, we used generative AI tools for:
\begin{itemize}
\item Producing or modifying scientific illustrations.
\item Selecting experiment parameters.
\item Writing or editing software.
\item Producing research artifacts.
\item Searching for information.
\item Improving manuscript readability.
\item Finding relevant publications.
\item Formatting citations and bibliographies.
\item Planning the manuscript’s organization.    
\end{itemize}

We have reviewed all AI-assisted work. We manually checked all LLM-formatted citations, verified and tested for LLM-generated code correctness, manually verified scientific illustrations for correctness and scientific accuracy, swept LLM-seeded hyperparameters, and manually verified dataset cleaning pipelines. The final manuscript has been fully read by multiple authors. We take responsibility for the final content of this work,
including text, claims or artifacts produced with the aid of generative AI.

\subsection*{Reproducibility statement}

All results presented in this manuscript are fully reproducible from the code and dataset submitted in the supplemental materials. All code and primary artifacts to generate the benchmark dataset are in the supplemental materials. Remote sensing download, embedding generation, and probe fitting has been verified to work on two separate machines. All figures and tables are sufficiently described to be reproducible using the benchmark pipeline. All code as well as the benchmark dataset will be released publicly upon publication.




\bibliography{iclr2027_conference}
\bibliographystyle{iclr2027_conference}
\newpage
\appendix

\renewcommand{\thefigure}{A\arabic{figure}}
\renewcommand{\thetable}{A\arabic{table}}
\setcounter{figure}{0}
\setcounter{table}{0}
\section{Appendix}
\subsection{Terms, Acronyms, and Purpose of Fine-Scale Vegetation Classification}
\label{app:terms}

\subsubsection{Vegetation and survey terms.}
\begin{itemize}[nosep]
    \item \textbf{Vegetation alliance:} A recurring assemblage of plant species that co-occur under similar environmental conditions. 
    \item \textbf{Vegetation classification:} A hierarchical system that names vegetation communities, from broad structural types down to alliances defined by their species.
    \item \textbf{Physiognomy (physiognomic):} The physical structure of vegetation, such as its dominant growth form (tree, shrub, herb) and height, rather than which species are present. The upper levels of the hierarchy are physiognomic.
    \item \textbf{Floristic:} Relating to the plant species that make up a community. The lower levels of the hierarchy are floristic.
    \item \textbf{Diagnostic species:} The species whose presence, dominance, or combination distinguishes one vegetation class from similar ones.
    \item  \textbf{Natural (including semi-natural) vegetation:} Vegetation where ecological
processes primarily determine species and site characteristics; that is, vegetation
comprised of a largely spontaneously growing set of plant species that are shaped by
both site and biotic processes \mbox{\citep{FGDC2008NVCS}}
    \item \textbf{Cultural vegetation:} Vegetation with a distinctive structure, composition,
and development determined by regular human activity \mbox{\citep{FGDC2008NVCS}}
    \item \textbf{Formation class, subclass, and formation:} The three upper vegetation hierarchy levels, distinguished by dominant growth form and broad climatic and ecological conditions (e.g., forest and woodland vs.\ shrubland and grassland).
    \item \textbf{Division, macrogroup, and group:} The three middle vegetation hierarchy levels, which add regional biogeography and increasingly specific sets of characteristic species.
    \item \textbf{Alliance:} A fine floristic level defined by one or more diagnostic species, usually the dominant species of the uppermost vegetation layer, together with its typical habitat. Alliances are the main fine-grained target in \VegBench.
    \item \textbf{Association:} The finest level, which subdivides an alliance by the species of its lower layers (e.g., shrub or herb understory) and the local site conditions they reflect.
    \item \textbf{Example path through the hierarchy:} A blue oak woodland survey is labeled Mesomorphic Tree Vegetation (formation class) $\rightarrow$ Temperate Forest (subclass) $\rightarrow$ Warm Temperate Forest (formation) $\rightarrow$ Madrean Forest and Woodland (division) $\rightarrow$ California Forest and Woodland (macrogroup) $\rightarrow$ Californian broadleaf forest and woodland (group) $\rightarrow$ \textit{Quercus douglasii} (alliance, defined by the dominant tree, blue oak) $\rightarrow$ \textit{Quercus douglasii} / \textit{Bromus} spp.--(\textit{Daucus pusillus}) (association, a blue oak canopy over annual grasses). Other associations in the same alliance have the same canopy over a different understory, such as the shrub \textit{Ceanothus cuneatus}.
    \item \textbf{Field survey:} An observation made on the ground at a surveyed location, where trained ecologists record the species present and their cover and assign a vegetation class. 
    \item \textbf{Relevé and rapid assessment:} The two main VegCAMP survey protocols. A relevé records all plant species and their cover within a fixed plot; a rapid assessment records the dominant and characteristic species more quickly with ocular estimates and is used to cover more sites.
    \item \textbf{Accuracy assessment (AA) survey:} A field survey collected after a draft vegetation map exists, specifically to measure the map's accuracy. The field crew is not shown the mapped label, so these surveys are independent of the map.
    \item \textbf{Expert vegetation map:} A map that divides a study area into polygons and assigns each polygon a vegetation class. Ecologists draw it by photointerpretation of aerial imagery, guided by field surveys and environmental data, or use classical supervised machine learning approaches.
    
    \item \textbf{Operational vegetation map (product):} A vegetation map produced and maintained by an agency or mapping program for real-world use, such as for land, wildfire, and wildlife management. Examples include VegCAMP expert maps and the LANDFIRE, CALVEG, and CWHR products.
    \item \textbf{Photointerpretation:} Delineating and labeling vegetation by visually interpreting aerial or satellite imagery.
    \item \textbf{Crosswalk:} A mapping between classes of two classification systems, e.g. going from vegetation alliance to CWHR, CALVEG, or WHR13 habitat types.
    \item \textbf{Land cover:} A broad description of what covers the surface (e.g., forest, grassland, water, urban). Land-cover classes are much coarser than vegetation communities.
    \item \textbf{Ecoregion and biome:} Large geographic regions with broadly similar climate, landforms, and biota (e.g., Olson ecoregions); each typically contains many vegetation communities.
    \item \textbf{Phenology:} Seasonal change in vegetation, such as leaf-out, flowering, or leaf drop. Deciduous plants shed their leaves seasonally; evergreen plants keep them year-round.
    \item \textbf{Hierarchical accuracy:} A partial-credit score in which a wrong alliance prediction still earns credit if it belongs to the correct group, macrogroup, division, or formation (Section~\ref{sec:metrics}).
\end{itemize}

\subsubsection{Acronyms used.}
\begin{itemize}[nosep]
    \item \textbf{AA:} Accuracy assessment
    \item \textbf{CALFIRE:} California Department of Forestry and Fire Protection
    \item \textbf{CALVEG:} Classification and Assessment with Landsat of Visible Ecological Groupings
    \item \textbf{CDFW:} California Department of Fish and Wildlife
    \item \textbf{CNPS:} California Native Plant Society
    \item \textbf{CWHR:} California Wildlife Habitat Relationships
    \item \textbf{EEA}: European Environment Agency
    \item \textbf{EPA:} Environmental Protection Agency
    \item \textbf{EUNIS:}  European Nature Information System
    \item \textbf{FGDC:} Federal Geographic Data Committee
    \item \textbf{GEE:} Google Earth Engine
    \item \textbf{GeoFM:} Geospatial foundation model
    \item \textbf{HLS:} NASA Harmonized Landsat-Sentinel-2 surface reflectance
    \item \textbf{IUCN:}  International Union for Conservation of Nature
    \item \textbf{LANDFIRE:} Landscape Fire and Resource Management Program
    \item \textbf{MCV:} \textit{A Manual of California Vegetation}
    \item \textbf{NAIP:} National Agriculture Imagery Program (0.6~m aerial imagery)
    \item \textbf{SCV:} Survey of California Vegetation
    \item \textbf{USDA-NASS:} U.S. Department of Agriculture National Agricultural Statistics Service
    \item \textbf{USNVC:} U.S. National Vegetation Classification
    \item \textbf{VegCAMP:} Vegetation Classification and Mapping Program
    \item \textbf{WHR13:} Wildlife Habitat Relationships 13 major land-cover types
\end{itemize}

\subsubsection{Purpose of vegetation mapping and classification.}\label{app:motivation}

Mapping vegetation alliance has three main conservation benefits in California and beyond: 1) supporting \textit{species habitat mapping}, 2) monitoring \textit{species habitat quality}, and 3) delineating \textit{rare, threatened, and endangered communities / species'} ranges.

First, vegetation alliance serves as a best-attempt approximation of animal species’ habitat for modeling species distribution~\citep{mayer1988cwhr}, an important task for conservation planning. Specifically, California Department of Fish and Wildlife (CDFW) uses VegCAMP vegetation maps for its Range and Distribution Mapping and Analysis Project (RADMAP) which generates species habitat maps (SHMs) that delineate locations where a species is most likely to be found based on its preferred habitat~\citep{CDFW_RADMAP}. 
Since CDFW is producing SHMs for thousands of species across the state, including imperiled plants and animals~\citep{CDFW_CannabisGrants2024}, these SHMs require vegetation alliance maps across a wide variety of alliances, as different species prefer different habitats. These maps are going to be used for CDFW’s Areas of Conservation Emphasis (ACE) conservation planning tool~\citep{CDFW_ACE}, which California is using to prioritize new areas to conserve towards its 30x30 conservation pledge~\citep{CNRA_Pathways30x30_2022}. 

Second, in the U.S. all states must delineate and monitor species habitat every decade as part of a State Wildlife Action Plan (SWAP)~\citep{CDFW_SWAP2025} in order to access billions of dollars in congressionally-approved U.S. fish and wildlife conservation funding~\citep{AFWA_SWAP_EightElements}. The purpose of SWAPs is to help prevent species' population decline to the point where new species would be listed under the Endangered Species Act (ESA). SWAPs help states identify species most at risk of ESA listing, understand why they are declining, and prioritize conservation interventions before those species decline to the point of needing ESA listing~\citep{AFWA_SWAP_EightElements}.

Third, some vegetation alliances are classified as sensitive natural communities, meaning they are rare globally or in California, and any development near these communities must go to environmental review~\cite{CDFW_SensitiveNaturalCommunities2026}. These vegetation communities are considered rare either because they contain a threatened species (e.g. sequoia groves), or because the unique assemblage of plant species at a site that is rare (e.g. ultramafic cypress woodlands).  Additionally, some vegetation communities are the exclusive habitat of endangered species such as the endangered salt marsh harvest mouse that exclusively lives in pickleweed mats~\cite{marcot2020habitat}, or threatened species like beavers which rely on aquatic and riparian vegetation alliances for habitat~\cite{moravek2025maximizing}.

In each of these cases, fine-scale vegetation maps are the conservation tool of choice. These alliance-level vegetation maps are such an integral part to so many of the state's conservation priorities that in 2007 the state passed legislation requiring the development and maintenance of a statewide vegetation mapping standard to support wildlife habitat conservation, identify wildlife corridors, and prioritize land-use and conservation decisions~\citep{California_SB85_2007}. To implement these standards, in 2022 the state adopted the Survey of California Vegetation mapping protocol in 2022 as its official mapping standard~\citep{CDFW2022SCVStandards}. This protocol mandates that an alliance-level vegetation map must have at least 80\% accuracy on accuracy assessment surveys to meet the legislatively-mandated standards~\citep{CDFW2022SCVStandards}. Under these new mapping standards, many of the state’s older expert vegetation alliance maps do not meet this quality threshold and are being actively revised or remapped by the state~\citep{CDFW_VegMappingProjects2025}. 

Beyond California, fine-scale vegetation classification and mapping are increasingly recognized as important tools for conservation planning internationally. In particular, technical guidance for implementing the Kunming--Montreal Global Biodiversity Framework (~\cite{gbf2022kunming}) identifies detailed national ecosystem classifications and maps as foundational to achieving the GBF's targets for biodiversity-inclusive spatial planning, ecosystem restoration, and protected area conservation~\citep{CBD_GBF_Indicators_2024}.

\subsection{Survey Data Cleaning and Label Harmonization}
\label{app:survey-cleaning}
For VegBench, we standardized the vegetation survey data from the VegCAMP DS1020 geodatabase~\citep{CDFWVegetationSurveyPoints} prior to constructing benchmark splits. This source data contains vegetation surveys collected across multiple vegetation mapping and classification projects. Across projects, there was variation in the vegetation classification system used, vegetation type names recorded in the field, and the taxonomic granularity of these field classifications. Since various vegetation classification systems exist within California~\citep{CNPS_MCVOnline, Sawyer2009MCV, CDFW_CWHR, CDFW_VegClassificationList}, we therefore developed a cleaning pipeline to harmonize these field surveys to one canonical vegetation hierarchy and classification system.

\subsubsection{Generating the vegetation hierarchy and classification system}\label{app:survey-cleaning-hierarchy}

We choose to harmonize the DS1020 vegetation survey data to the California Native Plant Society's (CNPS) Online Manual of California Vegetation (MCV,~\cite{CNPS_MCVOnline}). The MCV is considered the canonical list of accepted vegetation alliances and associations in California in compliance with the USNVC standards~\citep{iliyahUnitedStatesNational2022}, and all new vegetation alliances go through a rigorous process of verification by CNPS vegetation ecologists before being added to the MCV. Since not all of California's vegetation has been classified and mapped to the alliance level, new alliances and associations are constantly being added to the online MCV, making it a living document subject to changes, revisions, and additions~\citep{CNPS_AllianceChangeLog}.

Given the living nature of this vegetation hierarchy, we saved a snapshot of the online MCV, which serves as our authoritative list of valid vegetation alliance and association labels for our benchmark. The web pages of this site define the vegetation alliance names currently accepted in the MCV, the full vegetation hierarchy for these accepted alliances, and any vegetation associations matched to these alliances. Additionally, these pages list the crosswalk between alliances and CWHR and CALVEG classifications, historical names previously used for an alliance, plus a unique CaCode for each alliance. We then organized this information into a reference to match the vegetation types recorded in the DS1020 field surveys survey to this vegetation hierarchy. We additionally add association level CaCodes that correspond to the associations in the reference from the California Native Communities list \citep{CDFW_VegClassificationList} and WHR-13 labels \citep{CALFIRE_WHR13} by crosswalking with CWHR labels in the reference. All sources of data used in this draft were downloaded December 13th, 2026.

\subsubsection{Downloading and cleaning the vegetation surveys}\label{app:survey-cleaning-surveys}

For the vegetation surveys, we downloaded the DS1020 geodatabase from CDFW servers. Each vegetation survey includes a location, date, survey type, project, and vegetation classification. When a vegetation survey is collected, the vegetation type can often be determined in the field to the alliance or association level. Since the vegetation surveys in DS1020 span from the 1970s to 2023, multiple different version of California's vegetation hierarchy were used to classify these surveys in the field. As such, there is not one canonical vegetation type field across all DS1020 surveys, and the vegetation alliance labels can be found in the \mbox{\texttt{MCVAlliance, MCVName, FieldAlliance, FieldAssociation} and/or \texttt{CaCode}} fields in DS1020. These vegetation labels are not consistently populated in each field for every survey, and some locations, dates, and survey types contain overlapping information, requiring more in depth cleaning, which we describe below.

To link these disparate vegetation type fields from the surveys to our snapshot of the MCV, we go field by field in DS1020 to attempt to find a match with the reference. The pipeline first normalizes vegetation names and attempts to match the \texttt{MCV} fields to the reference. If direct matching fails, it checks manually specified alternate names, then California community codes, then field-assigned names, and then historical and common names in the reference. Specifically, we start with the \texttt{MCVAlliance} field, then \texttt{MCVName} when \texttt{MCVLevel} is at the alliance level, then matching known alliance aliases from the \texttt{MCVAlliance} field to the correct reference value, then \texttt{MCVName} when \texttt{MCVLevel} is at the association level, then \texttt{CaCode}, then \texttt{FieldAlliance}, then \texttt{FieldAssociation}, and, lastly, compare these fields to common and historical naming conventions.
For name-based fields, we begin by normalizing both the reference and survey strings by removing all non-alphabetic characters and removing common trailing words like "alliance", "association", "community", "forest", "grassland", etc. Occasionally, after assigning an alliance, an association match conflicts with the assigned alliance. In this case, the pipeline retains only the alliance and does not assign the association as we go from the most to least trusted label fields. If no alliance is assigned when an association is matched, all upper levels of the hierarchy can be filled with that label.

\subsubsection{Correcting and filtering the linked vegetation surveys}\label{app:survey-cleaning-filtering}

We also corrects mislabeled survey dates (e.g. May 5, 985 vs. May 5, 1985) and addresses duplicate or near-duplicate entries. We keep the most recent survey at a location and merges compatible surveys from the same location and time. If surveys collected at the same location and time disagree at the alliance level, we drop them. If the surveys agree at the alliance level but disagree at the association level, we merge the surveys to the alliance level and drop association labels.

Out of the 51,831 original surveys, the pipeline matches an alliance label to 43,402 surveys. The remaining are dropped due to not having a label, being dropped or merged in deduplication, or because the pipeline was unable to resolve a label.

\subsubsection{Linking vegetation surveys to expert vegetation maps}\label{app:survey-cleaning-maps}

To pair expert vegetation maps with the vegetation surveys in the benchmark, we download \mbox{\href{https://wildlife.ca.gov/Data/GIS/Vegetation-Data}{VegCAMP published maps}} We used vegetation survey and map data from the California Department of Fish
and Wildlife Biogeographic Information and Observation System (BIOS), which consist of polygons covering each project region \citep{%
cdfw_ds484,%
cdfw_ds2858,%
cdfw_ds2877,%
cdfw_ds2910,%
cdfw_ds2859,%
cdfw_ds986,%
cdfw_ds722,%
cdfw_ds201,%
cdfw_ds2899,%
cdfw_ds2812,%
cdfw_ds564,%
cdfw_ds2959,%
cdfw_ds2956,%
cdfw_ds566,%
cdfw_ds3073,%
cdfw_ds3089,%
cdfw_ds2940,%
cdfw_ds984,%
cdfw_ds200,%
cdfw_ds2965,%
cdfw_ds703,%
cdfw_ds1057,%
cdfw_ds1328,%
cdfw_ds1345,%
cdfw_ds1346,%
cdfw_ds2691,%
cdfw_ds2805,%
cdfw_ds2856,%
cdfw_ds3159,%
cdfw_ds3196,%
cdfw_ds169,%
cdfw_ds958,%
cdfw_ds996,%
cdfw_ds3130,%
cdfw_ds957,%
cdfw_ds2960,%
cdfw_ds3021,%
cdfw_ds3206,%
cdfw_ds997,%
cdfw_ds292,%
cdfw_ds2855,%
cdfw_ds160,%
cdfw_ds161,%
cdfw_ds162,%
cdfw_ds500,%
cdfw_ds711,%
cdfw_ds1029,%
cdfw_ds2676,%
cdfw_ds2963,%
cdfw_ds3187,%
cdfw_ds3221,%
cdfw_ds2891,%
cdfw_ds2890,%
cdfw_ds2632,%
cdfw_ds821,%
cdfw_ds3116,%
cdfw_ds616,%
cdfw_ds614,%
cdfw_ds615,%
cdfw_ds2945,%
cdfw_ds947,%
cdfw_ds995,%
cdfw_ds3123,%
cdfw_ds3126,%
cdfw_ds1094,%
cdfw_ds1095,%
cdfw_ds2924,%
cdfw_ds2943,%
cdfw_ds2946,%
cdfw_ds2944,%
cdfw_ds2957,%
cdfw_ds3193,%
cdfw_ds985,%
cdfw_ds166,%
cdfw_ds735,%
cdfw_ds165,%
cdfw_ds1019,%
cdfw_ds730,%
cdfw_ds2660,%
cdfw_ds3124,%
cdfw_ds3129,%
cdfw_ds2898,%
cdfw_ds2913,%
cdfw_ds2927,%
cdfw_ds2926,%
cdfw_ds2936,%
cdfw_ds172,%
cdfw_ds712,%
cdfw_ds939,%
cdfw_ds563,%
cdfw_ds983,%
cdfw_ds2961,%
cdfw_ds170,%
cdfw_ds1196,%
cdfw_ds2966,%
cdfw_ds3214,%
cdfw_ds1336,%
cdfw_ds1395,%
cdfw_ds2958,%
cdfw_ds2964,%
cdfw_ds2962,%
cdfw_ds1501,%
cdfw_ds1500,%
cdfw_ds770,%
cdfw_ds3131,%
cdfw_ds3212,%
cdfw_ds3034,%
cdfw_ds3033,%
cdfw_ds3305%
}. 
For each survey, we identify polygons that intersect the survey's coordinates, preferentially selecting polygons from maps associated with the survey's \texttt{ProjectCode}.

Since some regions of California have been mapped multiple times, multiple polygons may overlap a single survey.
For accuracy assessment surveys, we preferentially select the most recent map produced on or before the survey year.
For all other surveys, we preferentially select the earliest map produced on or after the survey year.
If no map satisfies these criteria, we select the map closest in time to the survey.
We determine map years using metadata associated with each map.
If multiple candidate polygons remain and their standardized alliance labels disagree, we do not assign an expert map label.

Once a vegetation alliance has been extracted from the expert map, we standardize the extracted alliance name using the same cleaning process from~\ref{app:survey-cleaning-surveys}. Since not all vegetation projects in California have completed expert vegetation maps, not every vegetation survey has an expert map associated with it. Additionally, in some cases the vegetation polygons that overlap a vegetation survey are only identified to the group, macrogroup or higher. We do not assign a label to polygons in either of those cases.

We additionally use these expert vegetation maps to identify when a vegetation stand associated with a given vegetation survey is \emph{pure} from the perspective of a geoFM footprint.
We do this because multiple vegetation alliances can occur within a single remote sensing image, and identifying surveys where an image likely contains one versus multiple vegetation classes can help analyze geoFM performance differences compared when spectral mixing may or may not be occurring.
We use the expert vegetation maps to crop a 135 x 135m and 2240 x 2240m square centered on the vegetation survey in question to determine if that entire footprint is the same vegetation alliance (pure) or not (impure) for each square.

\subsection{Additional Benchmark Details}

\subsubsection{Temporally Co-registering Surveys}
\label{app:temp_align}
Given the large temporal extent of the \mbox{\VegBench} vegetation surveys (1978-2023) with the relatively recent availability of remote sensing products, including Sentinel-2 availability only beginning in 2017, we consider three different temporal co-registration strategies:

\textbf{2017+ co-registered: } We only use surveys taken in 2017 or later and temporally co-register surveys to remote sensing imagery by taking the nearest remote sensing data in time to the survey collection date (see Appendix~\ref{app:remote-sensing} for details specific to each geoFM). This results in only 3,818 training surveys covering 266 unique alliances and 715 unique associations.

\textbf{All fixed: } We use all surveys and take remote sensing imagery closest to June 15, 2018 for each geoFM. This setting sacrifices temporal correspondence between the surveys and the remote sensing images used by the geoFMs in exchange for a substantially larger labeled training set. This subset has 24,137 training surveys covering 359 unique alliances and 1,567 unique associations.

\textbf{2017+ fixed: } We use only surveys taken in 2017 or later but take remote sensing imagery closest to June 15, 2018, like the \textit{all fixed} subset. This allows us to disentangle the benefits of using more training data and temporally co-registering inputs. 

We evaluate the accuracy tradeoffs between these three strategies in Section \ref{sec:coregisteredresults} and Figures ~\ref{fig:coregistered} and~\ref{fig:coregistered2}. We see in general using more data---even if not temporally co-registered---generally improves performance. Thus, for all subsequent analyses in this work we only use temporally fixed remote sensing imagery. This also matches the way expert vegetation maps are generated, where a single orthomosaicked remote sensing acquisition from the same date is used to build the map. Sometimes, the temporal difference for these vegetation can be years to decades between when a survey was collected and the date the remote sensing imagery used to build the map was collected. Vegetation ecologists choose to do this since, outside of extreme disturbances, vegetation alliances are thought to change very slowly, on the order of decades to centuries~\cite{hill2023low, wilfahrt2023nothing}. By using more vegetation surveys even if not precisely temporally co-registered, on average they tend to build more accurate maps~\cite{CDFW2022SCVStandards}. Our fixed temporal co-registration strategy reflects this tradeoff.

Co-registered imagery may also introduce seasonal variation in visual appearance that affects model performance. 



\subsubsection{Data Splitting}
\label{app:split}

To evaluate geoFMs with \mbox{\VegBench}, we hold out two different subsets of vegetation surveys: \emph{accuracy assessment} and \emph{spatially-partitioned} surveys.

\textbf{Accuracy assessment test partition.} As of 2022, California's vegetation mapping standards require that all vegetation mapping projects complete an \textit{accuracy assessment} of any generated expert vegetation map~\cite{CDFW2022SCVStandards}. For these accuracy assessments, each mapped vegetation alliance is evaluated, with the accuracy assessment survey locations are chosen so as to be spatially independent from the original surveys from which the map was built. In \mbox{\VegBench}, nearly 10,000 of our benchmark's surveys are these accuracy assessment surveys (Table~\ref{tab:hierarchy-shared-train-test-classes}), which we reserve for testing as a separate partition. After the accuracy of the expert vegetation map has been assessed, the map is often manually adjusted to fix poorly predicted alliances, then finally published. This process is long and involved, therefore less than half (44.8\%) of \mbox{\VegBench} accuracy assessment surveys have an annotated expert map alliance (see ~\ref{app:survey-cleaning-maps} for details on how maps and surveys are aligned).

\noindent \textbf{stratified test set partition.}
While the location of accuracy assessments are explicitly chosen to be spatially independent from the training surveys, oftentimes these surveys will be taken within 100\,m of a survey used for training, since many vegetation alliances are very small. As the size of the remote sensing imagery tiles we use to make vegetation alliance predictions with geospatial models can be as large as 6.72 x 6.72\,km for Landsat data, to investigate whether spatial train / test leakage may be influencing geoFM performance when evaluated using accuracy assessment surveys, we construct an additional spatially buffered test set partition that ensures no remote sensing training or validation imagery overlaps with a survey from the test set.

Since by definition fine-scale alliance-level vegetation is location-specific and regionally-constrained~(see \cite{iliyahUnitedStatesNational2022} for details), the choice of train/test buffer size must balance spatial separation between train/test partitions with vegetation class coverage. Smaller buffers allow greater vegetation class overlap between the train and test partitions but can cause spatial leakage between train and test (where the location of a test survey falls within the bounds of a training image), potentially leading to overly optimistic vegetation classification accuracy estimates due to this spatial dependence. On the other hand, larger buffers can significantly reduce vegetation class overlap and favor more common vegetation types with a larger spatial extent, particularly for rare or geographically localized alliances. 
We therefore group all surveys within a 4.752~km buffer using Euclidean distance in California Albers coordinates (EPSG:3310) to ensure that no training survey would fall within the spatial footprint of the coarsest imagery we evaluate, that being 224 $\times$ 224 pixel Landsat imagery which results in a 6.72 x 6.72\,km tile. 
This buffer size ensures reasonable spatial separation between the train, validation, and test partition, while ensuring that rare, geographically-limited vegetation alliances aren't systematically excluded from the benchmark.

We then assign grouped surveys to training, validation, and test partitions, targeting a 70\%/15\%/15\% proportion across the partitions. To do so, we minimize a weighted sum of three terms measuring squared deviations from these target proportions: (1) across all surveys, (2) averaged across vegetation mapping projects, and (3) averaged across project–alliance combinations. These three terms are weighted 45, 1, and 4, respectively, emphasizing the overall proportion of 70\%/15\%/15\% but still considering the balance within projects and alliances. 
We additionally minimize the number of surveys assigned to training within 47.52 m of an accuracy assessment survey with a weight of 50.
We first greedily assign groups in descending order of group size, prioritizing groups containing rarer project--alliance combinations when group sizes are equal. We then iteratively revisit the assignment of each group in randomized order, greedily reassigning groups to minimize the objective function. We perform up to 20 rounds of reassignment and stop early if no assignments change during a round.

Next, we exclude any remaining training surveys within 47.52~m of an accuracy assessment survey to reduce the risk of training and accuracy assessment surveys sharing a pixel in our coarsest imagery (Landsat at 30~m spatial resolution).
This excludes 164 surveys from the benchmark.

Lastly, we save two csv files. \texttt{zero\_shot.csv} contains the surveys with alliances that appear in validation, stratified test, or accuracy assessment test but not training; the rest of the surveys are saved to \texttt{benchmark.csv}.

\begin{table}[h]
  \centering
  \caption{
  Number of distinct \VegBench vegetation classes shared between the training, validation and test partitions at each level of the vegetation hierarchy, plus the number of surveys in each partition and across the entire benchmark. For the test sets, only vegetation classes shared between train and test set are reported in the class counts.
  For the stratified test and accuracy assessment test sets, 2017+ notes the number of classes / surveys from the full set that were collected after 2016. Additionally, for the accuracy assessment test set, "with expert map label" displays the number of full classes / surveys that overlap an expert map.}
  \label{tab:hierarchy-shared-train-test-classes}
  \small
  \setlength{\tabcolsep}{4pt}
  \begin{tabular}{lcccccccc}
    \toprule
    & Training & Validation & \multicolumn{2}{c}{Stratified test}
    & \multicolumn{3}{c}{Accuracy assessment test} & \textbf{Total} \\
    \cmidrule(lr){2-2} \cmidrule(lr){3-3} \cmidrule(lr){4-5}
    \cmidrule(lr){6-8} \cmidrule(lr){9-9}
    Hierarchy level & All years & All years & All years & 2017+
                    & All years & 2017+ & \shortstack{With expert\\map label} & All years \\
    \midrule
    Formation class & 6 & 6 & 6 & 6 & 6 & 5 & 6 & 6 \\
    Formation subclass & 10 & 10 & 9 & 9 & 9 & 7 & 8 & 10 \\
    Formation & 17 & 17 & 16 & 16 & 16 & 14 & 15 & 17 \\
    Division & 22 & 21 & 21 & 21 & 21 & 18 & 20 & 22 \\
    Macrogroup & 41 & 37 & 39 & 38 & 39 & 34 & 36 & 41 \\
    Group & 85 & 75 & 82 & 63 & 79 & 68 & 72 & 85 \\
    Alliance & 359 & 236 & 271 & 126 & 239 & 147 & 200 & 359 \\
    Association & 1,567 & 682 & 686 & 183 & 539 & 145 & 280 & 1,659 \\
    \midrule
    CALVEG & 198 & 171 & 181 & 126 & 169 & 134 & 158 & 198 \\
    CWHR & 47 & 46 & 47 & 39 & 45 & 41 & 43 & 47 \\
    WHR13 & 12 & 12 & 12 & 10 & 12 & 10 & 11 & 12 \\
    \midrule
    Surveys & 24,137 & 4,627 & 4,578 & 814 & 9,885 & 1,540 & 4,429 & 43,227 \\
    \bottomrule
  \end{tabular}
\end{table}

\subsection{Remote Sensing Data}
\label{app:remote-sensing}

We retrieved remote sensing imagery through Google Earth Engine (GEE), extracting $224 \times 224$ pixel tiles centered on each vegetation survey location. We used four imagery sources: Sentinel-2 Level-2A surface reflectance (\texttt{COPERNICUS/S2\_SR\_HARMONIZED})~\citep{sentinel2_copernicus}, Landsat 8 and 9 Collection 2 Tier 1 Level-2 surface reflectance~\citep{landsat_usgs}, USDA National Agriculture Imagery Program (NAIP) imagery (\texttt{USDA/NAIP/DOQQ})~\citep{naip_usda}, and NASA Harmonized Landsat Sentinel-2 (HLS) v2 imagery (\texttt{NASA/HLS/HLSL30/v002} and \texttt{NASA/HLS/HLSS30/v002}). 
We extracted tiles in EPSG:3310 at grid spacings of 0.6~m for NAIP, 10~m for Sentinel-2, and 30~m for Landsat and HLS, using nearest-neighbor resampling during reprojection.

For Sentinel-2, we downloaded the 12 surface-reflectance bands B01, B02, B03, B04, B05, B06, B07, B08, B8A, B09, B11, and B12. Candidate scenes intersecting each survey location were restricted to within 90 days before or after the requested date and required to have a scene-level \texttt{CLOUDY\_PIXEL\_PERCENTAGE} of at most 80\%. We additionally masked pixels using the Sentinel-2 Scene Classification Layer (SCL), excluding classes corresponding to no data, saturated or defective pixels, cloud shadow, medium- and high-probability cloud, cirrus, and snow or ice. The remaining scenes were ordered by absolute temporal distance from the requested date, and up to three observations closest to the requested date were combined using a per-pixel median composite. We resampled all bands to a common $224 \times 224$ pixel grid at 10 m resolution (EPSG:3310) using nearest-neighbor resampling, and, finally, reflectance values were scaled by 0.0001

For Landsat, we retained the blue, green, red, near-infrared, and two shortwave-infrared surface-reflectance bands from Collection 2 Level-2 imagery. We selected the acquisition closest to the requested date and applied pixel-level quality masking using \texttt{QA\_PIXEL} and \texttt{QA\_RADSAT}. Reflectance values were scaled by 0.0000275 with an offset of $-0.2$.

For NAIP, we used the GEE \texttt{USDA/NAIP/DOQQ} collection and selected
the temporally closest acquisition intersecting each survey location rather
than constructing a multi-scene composite. We retained the red, green, and
blue bands and the near-infrared band when present in the source acquisition.

We additionally downloaded HLS v2 L30 and S30 observations at 30~m resolution for Prithvi-v2 HLS, using blue, green, red, near-infrared (narrow near-infrared for S30), and two shortwave-infrared bands. Four acquisitions are selected from within nine calendar months before or after the target date to minimize the total absolute deviation from anchor offsets of $-6$, $-2$, $+2$, and $+6$ calendar months, while enforcing 1--6 calendar months between consecutive observations. Each acquisition must have at most 1\% missing pixels per band and at most 20\% cloud/shadow coverage across the patch, as determined from HLS Fmask. Cloud and shadow pixels are masked in the downloaded imagery.

We constructed two temporal variants of the imagery. In the
coregistered collection, the requested imagery date was the date of
the corresponding vegetation survey. In the fixed collection, all
survey locations used a common requested date of June 15, 2018.

\subsection{GeoFM Models and Baselines}
\label{app:model-details}

\begin{table*}[h]
\centering
\caption{Input data and pretraining targets / supervision used by the
evaluated representations.}
\label{tab:model_data_sources}
\scriptsize
\renewcommand{\arraystretch}{1.25}
\begin{tabularx}{\textwidth}{
    >{\raggedright\arraybackslash}p{0.20\textwidth}
    >{\raggedright\arraybackslash}p{0.29\textwidth}
    >{\raggedright\arraybackslash}X}
\toprule
\textbf{Model / feature} &
\textbf{Input source} &
\textbf{Target / supervision source} \\
\midrule

AlphaEarth {\tiny ~\citep{brown2025alphaearth}} &
Sentinel-1, Sentinel-2, Landsat 8/9 time series & Reconstruction/prediction across inputs and
ALOS PALSAR ScanSAR Level 2
, GEDI L2A 
, ERA5-Land, GRACE, Copernicus DEM GLO-30,
NLCD 2019 \& 2021, Wikipedia geocoded articles, GBIF research grade observations with taxonomy text
\\ 

OlmoEarth {\tiny ~\citep{herzog2026olmoearth}} &
Sentinel-1, Sentinel-2, Landsat 8/9 time series & Reconstruction/prediction across inputs and
OpenStreetMap, ESA WorldCover, USDA Cropland Data Layer,
SRTM DEM, canopy height, WorldCereal \\

TESSERA v1  {\tiny ~\citep{feng2026tessera}} &
Sentinel-1 SAR, Sentinel-2 time series &
Self-supervised using
Barlow Twins \\

Prithvi-EO-2.0 600M-TL {\tiny ~\citep{szwarcman2025prithvi}} &
Harmonized Landsat--Sentinel-2 imagery, latitude/longitude, acquisition time &
Masked image reconstruction \\

Clay v1.5 {\tiny ~\citep{clay2023}} &
NAIP or Sentinel-2 imagery, wavelength, spatial resolution (GSD),
latitude/longitude, acquisition time &
NAIP aerial imagery, LINZ New Zealand aerial imagery, MODIS, DINOv2 teacher supervision
\\

DINOv3 {\tiny ~\citep{simeoni2025dinov3}} &
RGB imagery &
Self-distillation on SAT-493M (Sat) or LVD-1689M
\\

ProM3E-Sat ~\citep{sastry2026prom3e} &
Sentinel-2 embedding &
Masked reconstruction across paired species iNaturalist image, iNaturalist audio, taxonomy text, lat/lon, Sentinel-2, and WorldClim-2 embeddings
\\

TaxaBind-Sat {\tiny ~\citep{sastry2025taxabind}} &
Sentinel-2 imagery &
Contrastive alignment with paired Sentinel-2 and iNaturalist-2021
ground-level species imagery (iSatNat)
\\

CRISP {\tiny ~\citep{huynh2024crisp}} &
NAIP imagery &
Contrastive alignment with paired NAIP and iNaturalist
ground-level plant imagery (Nature Multi-View)
\\

Deepbiosphere {\tiny ~\citep{gillespie2024deepbiosphere}} &
NAIP imagery, WorldClim-2 &
GBIF research grade observations
with genus- and family-level supervision
\\

SatCLIP {\tiny ~\citep{klemmer2025satclip}} &
Latitude/longitude &
Contrastive alignment with Sentinel-2 imagery
from S2-100K
\\

MOSAIKS {\tiny ~\citep{rolf2021MOSAIKS}} &
RGB imagery &
Unsupervised random convolutional features from
randomly sampled image patches
\\
\midrule
NAIP center pixel {\tiny ~\citep{naip_usda}} &
NAIP imagery &
None; direct feature
\\

Sentinel-2 center pixel {\tiny ~\citep{sentinel2_copernicus}} &
Sentinel-2 imagery &
None; direct feature
\\

Landsat center pixel {\tiny ~\citep{landsat_usgs}} &
Landsat imagery &
None; direct feature
\\

NASA WERK LiDAR {\tiny ~\citep{nasa_werk_lidar_30m_2026}} &
30 m LiDAR-derived topography, ecosystem
structure layers &
None; direct features
\\

POLARIS soil properties {\tiny ~\citep{chaney2019polaris}} &
30 m soil texture, organic matter, pH, hydraulic conductivity,
bulk-density, water-retention properties &
None; direct features
\\

Latitude and longitude &
Latitude/longitude &
None; direct features
\\

Copernicus DEM GLO-30 (2021) {\tiny ~\citep{copernicus_dem_glo30}} &
30 m Copernicus GLO-30 surface elevation &
None; direct feature
\\

Latitude/longitude + Copernicus GLO-30 {\tiny ~\citep{copernicus_dem_glo30}} &
Latitude/longitude, 30 m Copernicus GLO-30 surface elevation &
None; direct features
\\
\midrule
ResNet50 {\tiny ~\citep{he2016resnet}} &
RGB or multispectral Imagery &
Supervised ImageNet-1K classification weight initialization
\\

ViT-L/16 {\tiny ~\citep{dosovitskiy2020ViT16}} &
RGB or multispectral Imagery &
Supervised ImageNet-1K classification weight initialization
\\

\bottomrule
\end{tabularx}
\end{table*}

\subsubsection{GeoFM Embedding Implementation}\label{sec:geofms}

Here we describe how all geoFM embeddings and baselines were generated.

All geoFMs were used as frozen feature extractors with the following implementation choices:

\begin{itemize}
    \item \textbf{DINOv3~\citep{simeoni2025dinov3}:}
We used the DINOv3 ViT-L/16 checkpoint pretrained on LVD-1689M and used the final-layer CLS-token as the embedding. 
For each imagery source, only the RGB was kept, center-cropped to $224\times224$ pixels, and
normalized using ImageNet statistics. 

\item \textbf{DINOv3-SAT~\citep{simeoni2025dinov3}}
We used the satellite-pretrained DINOv3-SAT ViT-L/16 SAT-493M and used the final-layer CLS-token as the embedding. For each imagery source, only the RGB was kept, center-cropped to $224\times224$ pixels, and
normalized using the statistics
released for SAT-493M.

\item \textbf{CRISP~\citep{huynh2024crisp}}
We used the released CRISP remote-sensing encoder, a four-channel ResNet-50
trained by contrastively aligning colocated NAIP and ground-level plant images,
and retained its 512-dimensional aerial-image representation. To generate embeddings, NAIP tiles were
center-cropped to $224\times224$ pixels, scaled to $[0,1]$, and normalized with
the channel statistics used during CRISP training. For historical RGB-only NAIP
acquisitions, the absent near-infrared channel was filled with its training-set
mean so that it was zero after normalization.

\item \textbf{Deepbiosphere~\citep{gillespie2024deepbiosphere}}
We extracted the final 2,048-dimensional layer before species prediction from Deepbiosphere, which combines a four-band NAIP-trained TResNet branch with an MLP
branch trained on 19 WorldClim BioClim variables. To generate embeddings, NAIP tiles were center-cropped to a $224\times224$-pixel image, scaled to $[0,1]$, and normalized per-channel with statistics from the original paper. Missing near-infrared data in historical
RGB-only acquisitions were filled with the near-infrared training mean. 

\item \textbf{SatCLIP~\citep{klemmer2025satclip}}
We used the released \texttt{SatCLIP-ViT16-L40} location encoder. Embeddings were generated with  lat/lon survey coordinates.

\item \textbf{AlphaEarth Foundations v2.1~\citep{brown2025alphaearth}}
We sampled the 64-dimensional annual AlphaEarth Foundations embedding at each
survey coordinate through Google Earth Engine. Coregistered surveys used the
embedding layer for the survey year, with surveys before product coverage
assigned to the 2017 layer. Fixed-date surveys used the 2018 layer. 

\item \textbf{TESSERA v1~\citep{feng2026tessera}}
We sampled the hosted 128-dimensional TESSERA v1 annual representation at each
survey point using GeoTESSERA. Coregistered surveys used their survey year when
available and otherwise the closest published year, so pre-Sentinel surveys
used 2017. All fixed-date surveys used 2018. 

\item \textbf{OlmoEarth v1.3~\citep{tseng2026olmoearth}} 
We sample the hosted annual 128-dimensional OlmoEarth v1.3 product at the 10~m pixel containing each survey coordinate. Fixed-date inputs use calendar year 2018; co-registered inputs use the survey calendar year.

\item \textbf{Clay v1.5~\citep{clay2023}}
We sampled precomputed Clay v1.5 embeddings hosted by Source Cooperative. For NAIP embeddings, we used the \newline corrected 
\texttt{\hyperlink{https://source.coop/clay/clay-v1-5-naip-2}{clay-v1-5-naip-2}} product. Coregistered
surveys used the closest available NAIP imagery year, breaking ties with the earlier year, and fixed date surveys first used NAIP 2018 imagery. For Sentinel-2 Clay embeddings, we used the 256-dimensional LGND
\texttt{\hyperlink{https://source.coop/clay/lgnd-embeddings/monthly-aggregated/model_version=v1.5/collection=sentinel-2-l2a/chip_size=1280m/dims=256}{monthly-1280m-256d}} product. Dates before product coverage used the earliest available month, and other unavailable dates used the nearest month.



\item \textbf{Prithvi-EO-2.0 (four-observation HLS)}~\citep{szwarcman2025prithvi}
We used the same 600M-TL checkpoint with the four-date HLS sequences. Each patch is center-cropped to $224\times224$ pixels and normalized once using the released six-band DN statistics. We supply acquisition year/day-of-year coordinates and patch-center latitude/longitude, then mean-pool final-layer tokens over space and time, excluding CLS, to obtain 1,280 dimensions. Fixed-date sequences use June 15, 2018 as the anchor; co-registered sequences use the survey date.

\item \textbf{TaxaBind-Sat~\citep{sastry2025taxabind}}
We generated TaxaBind-Sat representations from \newline Sentinel-2 RGB bands B04, B03,
and B02. Reflectances were scaled to $[0,1]$, after which images were resized,
center-cropped, and normalized with ImageNet mean and standard deviation.

\item \textbf{ProM3E-Sat~\citep{sastry2026prom3e}}
We used the same Sentinel-2 preprocessing and TaxaBind satellite encoder as for
TaxaBind-Sat. The resulting TaxaBind-Sat vector was placed in ProM3E's satellite
slot and all other modalities were marked unavailable. We retained all hidden
tokens and flattened them into a 7,168-dimensional vector.

\end{itemize}

\subsubsection{Hand-Designed Feature Baseline Implementations}\label{sec:baselines}

For all baselines, missing and malformed input values at survey sites  were filled with medians
estimated from the selected training rows and paired with missingness
indicators. Missing categorical values were treated as an additional category. Missing continuous values were imputed using the median value for each input.

\begin{itemize}



\item \textbf{NASA WERK LiDAR~\citep{nasa_werk_lidar_30m_2026}}
We sampled each of the 21 WERK canopy-height, digital-surface, and digital-terrain rasters
at all survey coordinates, and any nonsense values outside the range $[-500,9000]$ were treated as missing.

\item \textbf{Copernicus GLO-30 Elevation~\citep{copernicus_dem_glo30}}
We used the 2021 Copernicus DEM GLO-30 mosaic at each survey coordinate to infer elevation.

\item \textbf{POLARIS Soil Properties~\citep{chaney2019polaris}}
We used the POLARIS mean estimates for clay, sand, silt, pH, organic matter,
bulk density, saturated hydraulic conductivity, saturated water content,
$\alpha$, and $n$ at depths of 0--5, 5--15, 15--30, and 30--60 cm. 

\item \textbf{Latitude and Longitude}
The spatial baseline consisted of the authoritative survey longitude and
latitude in WGS84 coordinate reference system.

\item \textbf{Remote Sensing Imagery Center Pixels}
We constructed sensor-specific spectral baselines by using the center pixel of every band for NAIP, Sentinel-2, and Landsat. For an
even-sized raster, the selected pixel was $(\lfloor h/2\rfloor,
\lfloor w/2\rfloor)$. Values were used in their raw reflectance units without scaling.

\end{itemize}

For Clay NAIP embeddings and hand-designed continuous features, not every survey had a valid embedding or value.
Therefore, we fitted component-wise median imputation using only the selected training rows for each run. Missing values in training, validation, and test rows were replaced with these same training-derived medians. We additionally supplied binary missingness indicators so that the classifier could distinguish imputed values from observed values. Each indicator was one when the corresponding input was missing and zero otherwise.

\subsubsection{MOSAIKS ~\citep{rolf2021MOSAIKS}}\label{sec:mosaiks}
We adapted the original empirical MOSAIKS random-feature construction
to native-resolution California NAIP imagery by building a local
filter bank from imagery outside buffered benchmark survey
locations. The filter bank was learned from 100,000 randomly
sampled $3\times3\times3$ RGB patches and reduced to 4,096 filters by uniform
sampling without replacement. Patch preprocessing used the released
normalization and ZCA transform with bias 0.001, including the two applications
of the symmetric inverse-square-root ZCA matrix in the \href{https://github.com/Global-Policy-Lab/mosaiks-paper}{released v1.0 code}. A
fixed random seed of zero was used.
To avoid benchmark leakage, candidate filter-bank chips were sampled outside a
4,752-m buffer around every survey coordinate. One native-resolution
$224\times224$-pixel chip was sampled from each eligible NAIP tile, after
eroding tile footprints sufficiently to keep chips within the raster boundary.
Survey features were then computed from native $224\times224$-pixel NAIP RGB
crops. We globally averaged positive and negative convolutional responses
separately, producing 8,192 features per survey. The same filter bank was used for fixed and co-registered imagery.

\subsubsection{ResNet and ViT Baseline Training}\label{sec:sup_tune}
ResNet-50 and ViT-L/16 are initialized from ImageNet-1K weights and fine-tuned end to end on RGB image tiles center-cropped to $224\times224$ pixels, with a separate model for each input source and hierarchy level. Both use AdamW for up to 30 epochs with early stopping (patience 5), keeping the checkpoint with the highest validation macro-F1. ResNet-50 uses a batch size of 32, learning rate $10^{-4}$ with cosine decay, and weight decay $10^{-4}$. ViT-L/16 uses a batch size of 16, a constant learning rate
of $10^{-5}$, weight decay $10^{-2}$, and label smoothing of 0.1 for vegetation-hierarchy targets (zero for CALVEG, CWHR, and WHR13).

\subsubsection{Linear Probe Hyperparameter Selection}\label{sec:probe}
For every frozen representation and hand-designed feature set, we standardize features using training-set statistics and fit an L2-regularized multinomial logistic regression (L-BFGS, up to 2,000 iterations), with a separate probe for each hierarchy level. The inverse regularization strength is selected from $C \in \{0.01, 0.1, 1, 10, 100\}$ by validation macro-F1. 
\label{sec:probe_tune}

\subsection{Extended Results}
\label{app:extendedresults}

\subsubsection{How does balanced accuracy change along the hierarchy?}
\label{sec:balancedhierarchy}
\begin{figure}[h]
\begin{subfigure}{\linewidth}
    \centering
    \includegraphics[width=0.995\linewidth]{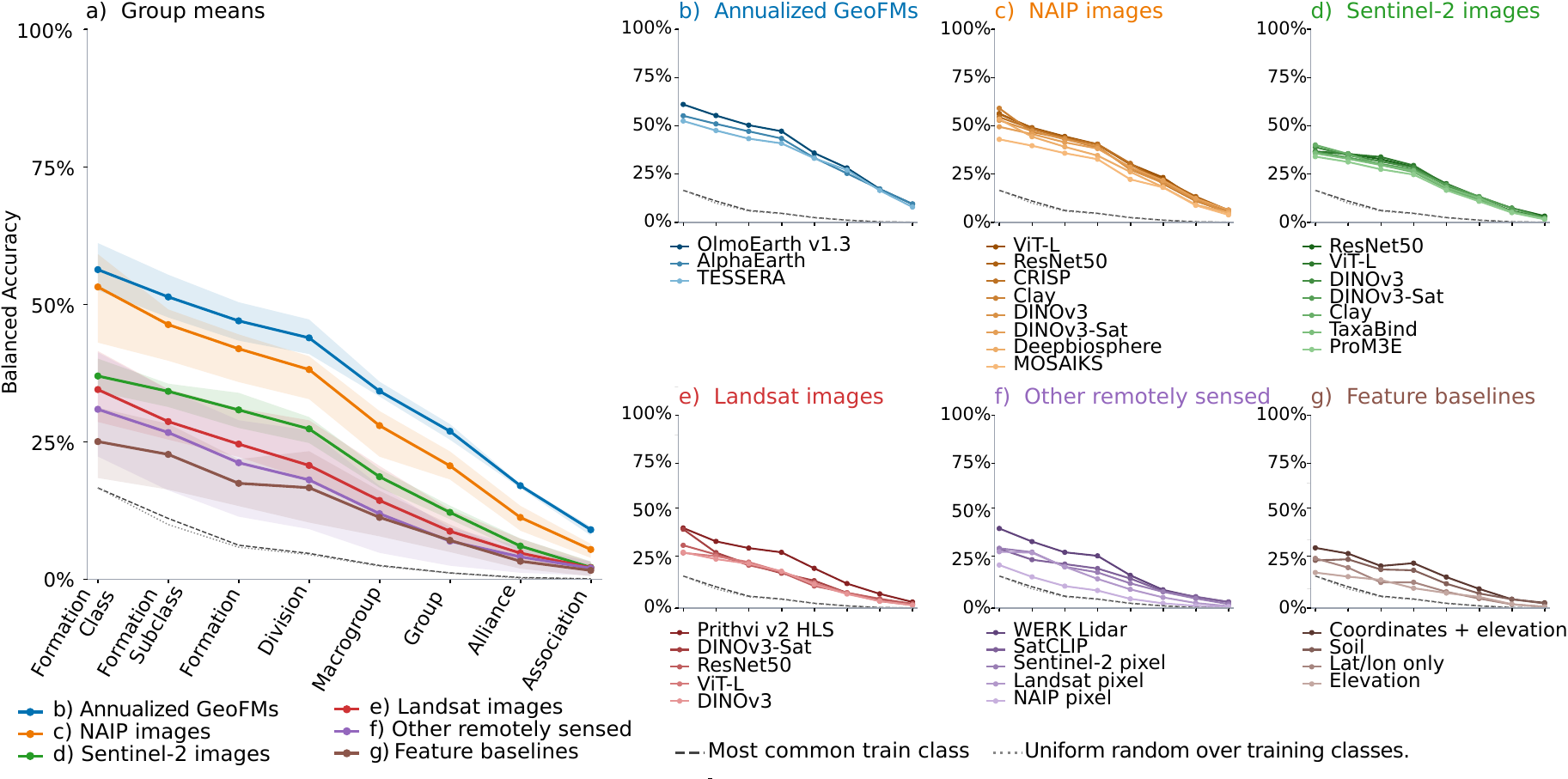}
    \caption{\textbf{Balanced Accuracy}}
    \label{fig:hierarchy-balanced}
\end{subfigure}
\begin{subfigure}{\linewidth}
    \centering
    \includegraphics[width=0.995\linewidth]{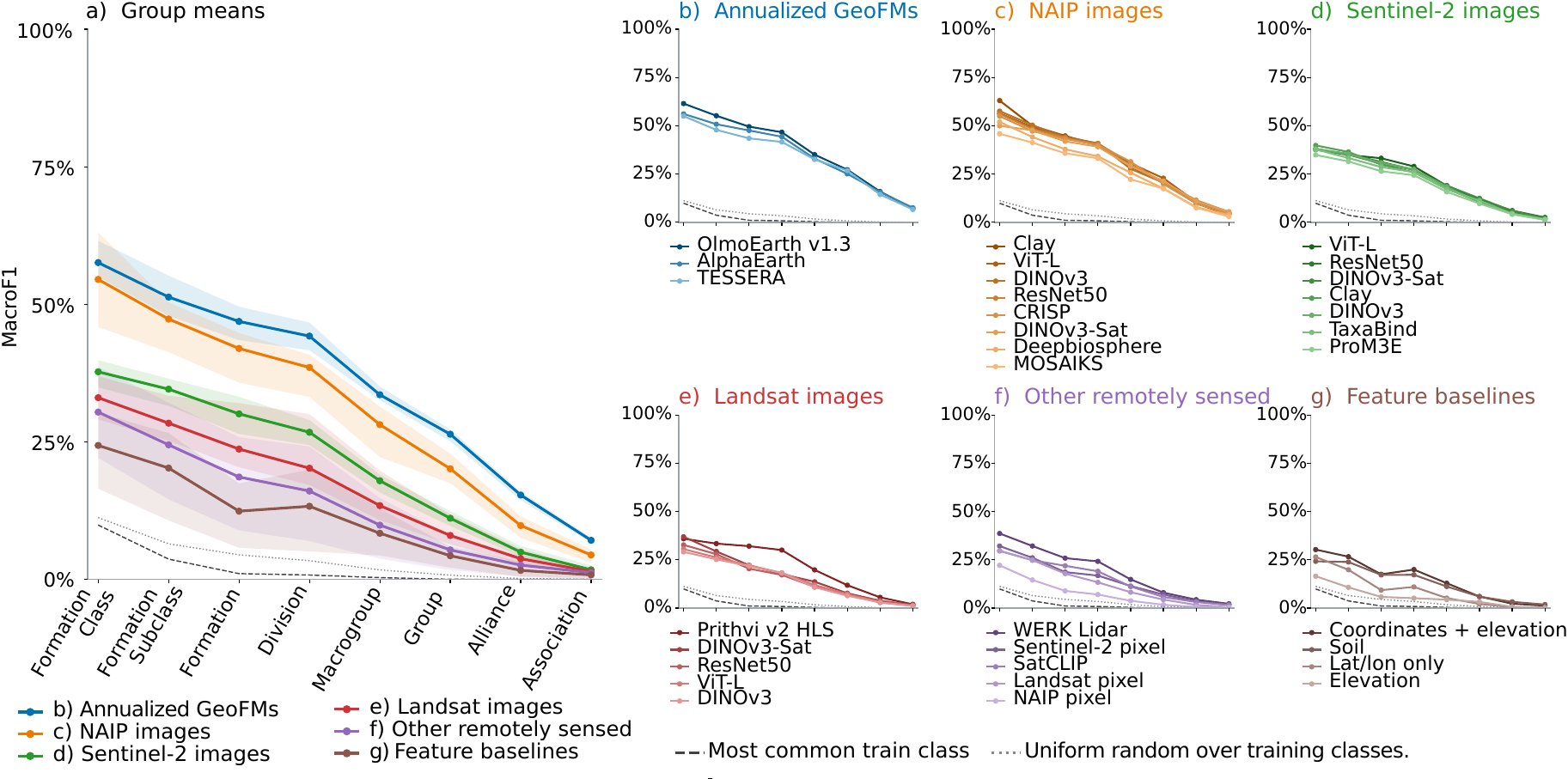}
    \caption{\textbf{Macro-F1}}
    \label{fig:hierarchy-f1}
\end{subfigure}
    \caption{\textbf{Models show similar patterns for \textbf{(a)} balanced accuracy and \textbf{(b)} macro-F1 compared to standard accuracy along the vegetation hierarchy.}}
\end{figure}

Similar to standard accuracy results in Fig. \ref{fig:hierarchy}, balanced accuracy in Fig.~\ref{fig:hierarchy-balanced} is higher for annualized geoFMs and NAIP image-based embeddings, but decreases as the vegetation hierarchy gets finer. Overall, performance is skewed lower compared to overall accuracy as the less common, and thus harder to identify, alliances have a higher weighting in balanced accuracy calculation. We see similar trends for macro-F1 (Appendix\mbox{~\ref{app:macro-f1}})

\subsubsection{How does sensor resolution affect model accuracy?}
\label{sec:sensorresults}

\begin{figure}[h]
    \centering
    \includegraphics[width=0.995\linewidth]{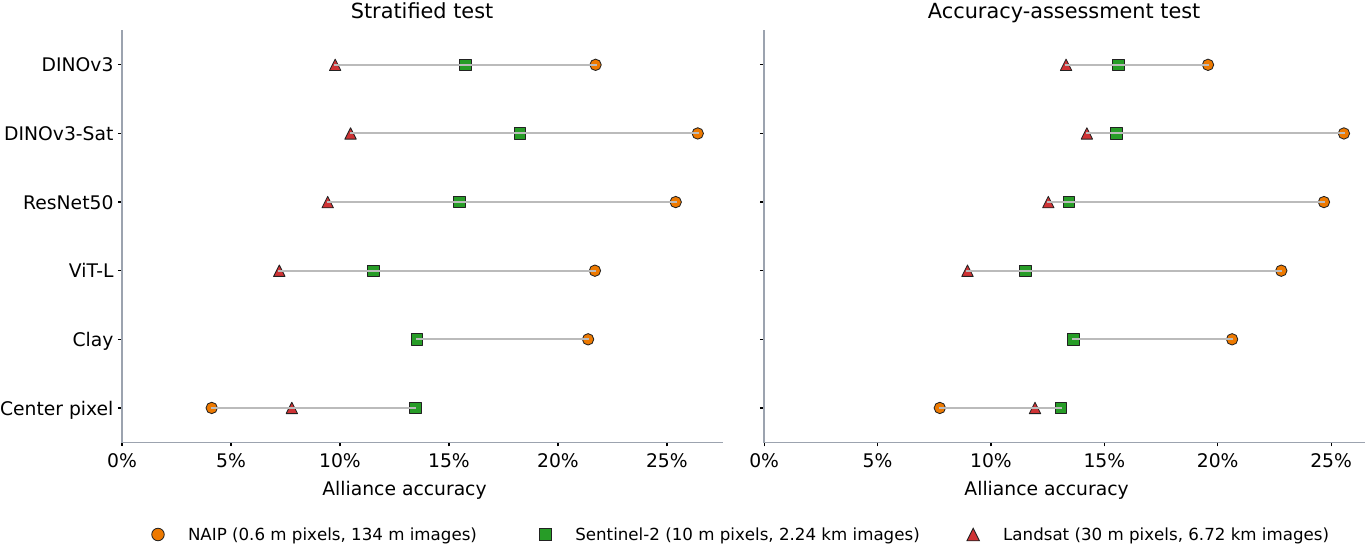}
    \caption{\textbf{High resolution NAIP imagery-based embeddings overwhelmingly outperform Sentinel-2 and Landsat-based approaches for predicting vegetation alliance}. Accuracy for embeddings from five single-image models compared across three different sensor modalities. Both Sentinel-2 and NAIP data is in training distribution for Clay, plus Landsat for ViT-L and ResNet50. Sentinel-2 and Landsat are out of distribution for DinoV3-Sat.}
    \label{fig:sensor-ablation}
\end{figure}

In Fig.~\ref{fig:sensor-ablation}, geoFM embeddings and remotely sensed baselines tested with both NAIP, Sentinel-2, and Landsat imagery perform on average overwhelmingly better at predicting vegetation alliance from NAIP imagery than either Sentinel-2 or Landsat imagery. NAIP-based embeddings perform nearly twice as well as Sentinel-2 and more than double Landsat imagery for most geoFMs. This trend holds for models trained end-to-end on imagery (ResNet50, ViT-Large), trained on both modalities (Clay), and for which imagery is out of the training set distribution (DinoV3, DinoV3-Sat). Only for the center pixel baseline is NAIP imagery worse, likely due to the few number of bands and high reflectance variance for individual pixels.

\subsubsection{How does accuracy change across vegetation survey strategies?}
\label{sec:surveytyperesults}

\begin{figure}[h]
    \centering
    \includegraphics[width=0.85\linewidth]{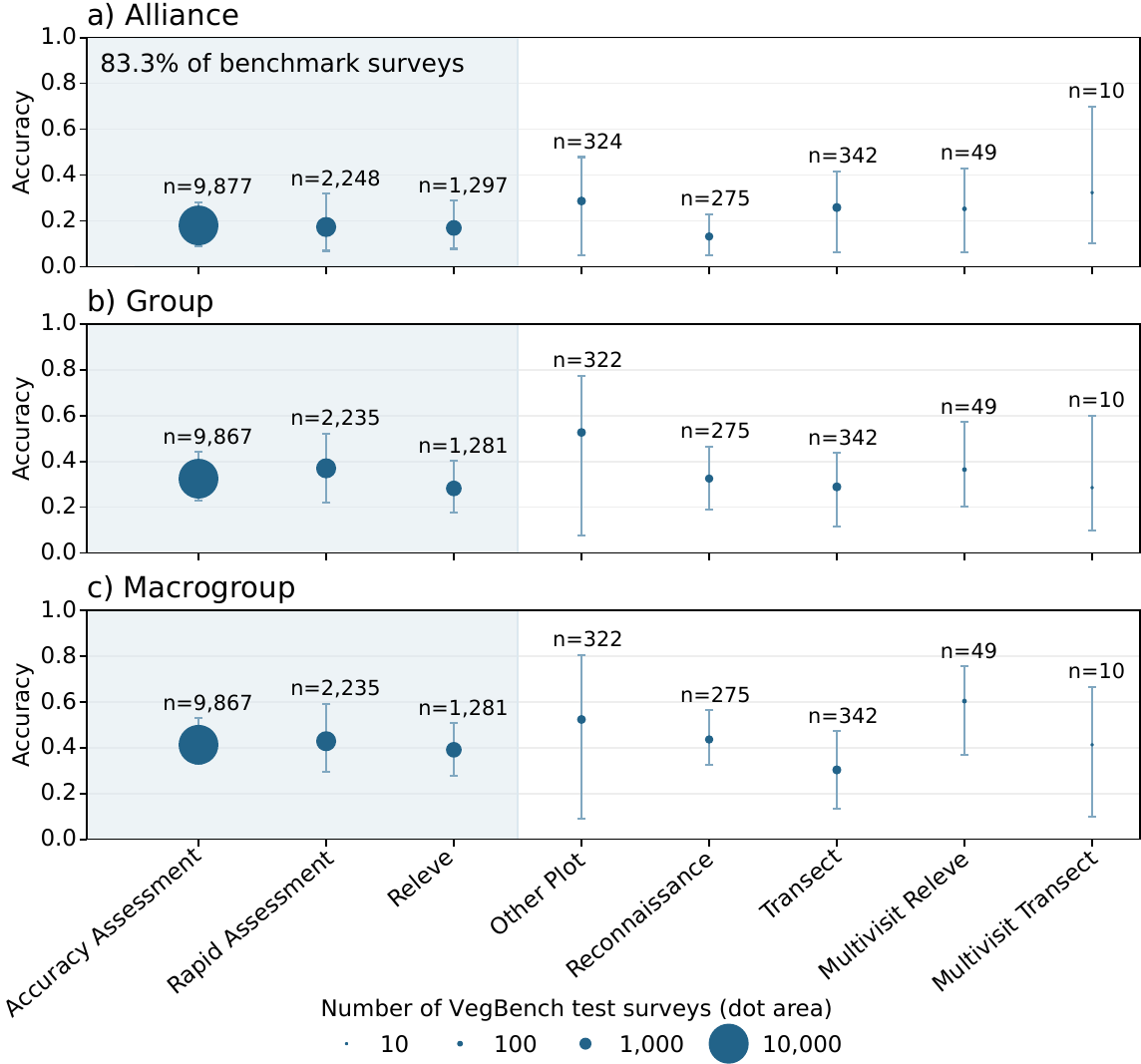}
    \caption{\textbf{Vegetation survey collection methodology has little influence on geoFM performance.} Accuracy on stratified and accuracy assessment test surveys for all geoFMs, excluding the remote sensing and feature baselines. 83.3\% of vegetation surveys are collected with three survey methodologies: accuracy assessments, rapid assessments, and releves. The circle represents the mean across all geoFMs, and the size the number of surveys that use that survey collection methodology. Whiskers represent the min and max across all geoFMs.
    }

    \label{fig:surveytype}
\end{figure}

Comparing alliance classification accuracy across the eight displayed vegetation survey types, we see on average across all geoFMs (excluding the remote sensing and feature baselines) that accuracy changes little with vegetation survey type. Especially for accuracy assessment, rapid assessment, and releve surveys, which make up 83.3\% of \mbox{\VegBench} surveys, the range of geoFM performance is nearly identical, indicating that the way vegetation surveys were collected in the field has little influence on downstream geoFM performance in our benchmark. Indeed, many of the other five survey types are older vegetation surveying methodologies that were phased out with the adoption of the standardized Survey of California Vegetation protocol~\cite{CDFW2022SCVStandards}.

\subsubsection{How does accuracy change when classes are spectrally mixed?}
\label{sec:pixelpurityresults}

\begin{figure}[h]
    \centering
    \includegraphics[width=0.995\linewidth]{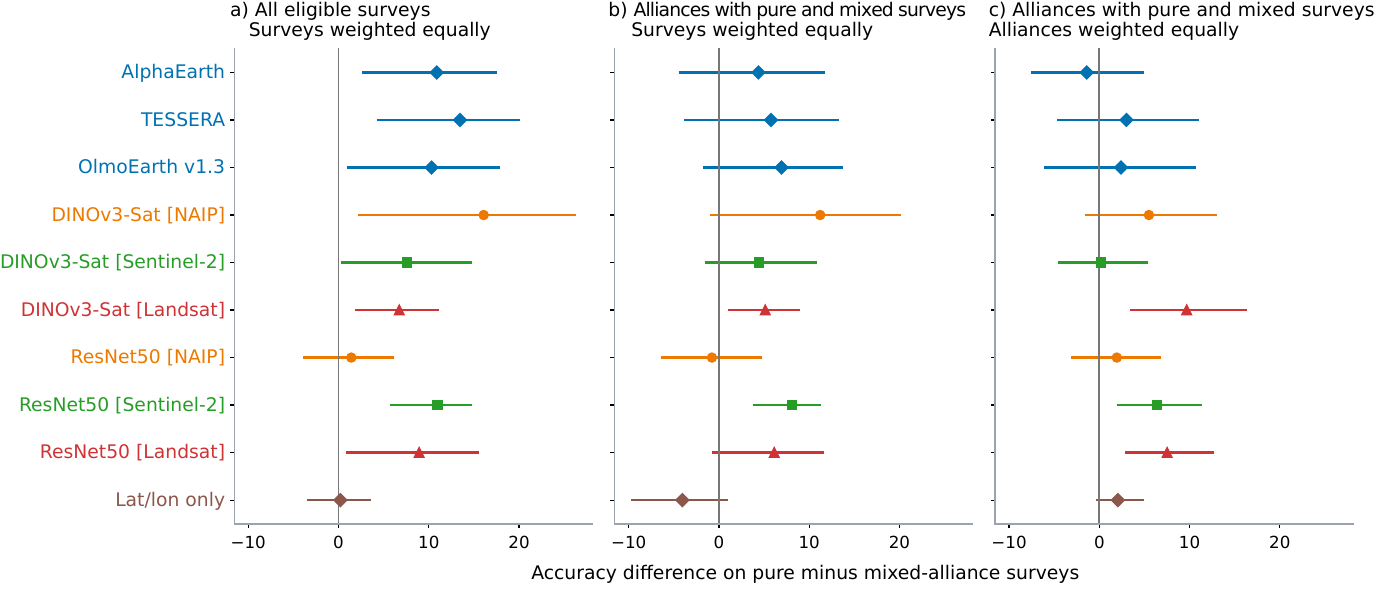}
    \caption{\textbf{Models generally predict vegetation alliance better on pure than mixed surveys, but the difference depends on alliance composition and weighting.} Pure surveys have one mapped alliance throughout their $135\times135$~m footprint. \textbf{a)} All eligible alliances, weighting surveys equally. \textbf{b)} Only the 45 alliances with both pure and mixed surveys, weighting surveys equally. \textbf{c)} The same 45 alliances, weighting alliances equally. Bars show 90\% bootstrap confidence intervals from 10,000 resamples of whole alliances.}
    \label{fig:pixelpurity}
\end{figure}

We call a survey \emph{pure} when the expert map assigns a single alliance to its entire $135\times135$~m footprint, and \emph{mixed} otherwise. Almost every model is more accurate on pure surveys when pooling all eligible accuracy assessment surveys (Fig.~\ref{fig:pixelpurity}a). However, this comparison also reflects differences in alliance composition and sampling frequency between pure and mixed surveys. For example, AlphaEarth achieves 34.2\% accuracy on pure surveys versus 23.3\% on mixed surveys. Restricting the comparison to the 45 alliances with both conditions increases its mixed-survey accuracy to 29.8\%, reducing the gap to 4.4 percentage points (Fig.~\ref{fig:pixelpurity}b). Giving these alliances equal weight further changes the difference to -1.4 percentage points (Fig.~\ref{fig:pixelpurity}c).

Across the full model suite, equally weighted paired-alliance differences average 1.3 percentage points for time-series geoFMs, 4.9 for NAIP image models, 3.7 for Sentinel-2 image models, 4.5 for Landsat image models, and 2.1 for the coordinate baseline. NAIP image models show the largest group-average difference, achieving 1.27 times the accuracy on pure versus mixed surveys. Overall, model rankings remain strongly correlated across the two conditions (Spearman $\rho \approx$ 0.92 in the paired, alliance-weighted comparison), indicating that the broad performance rankings persist despite spectral mixing.

\subsubsection{How do results differ across co-registration design choices?}
\label{sec:coregisteredresults}
\begin{figure}[h]
    \centering
    \includegraphics[width=0.995\linewidth]{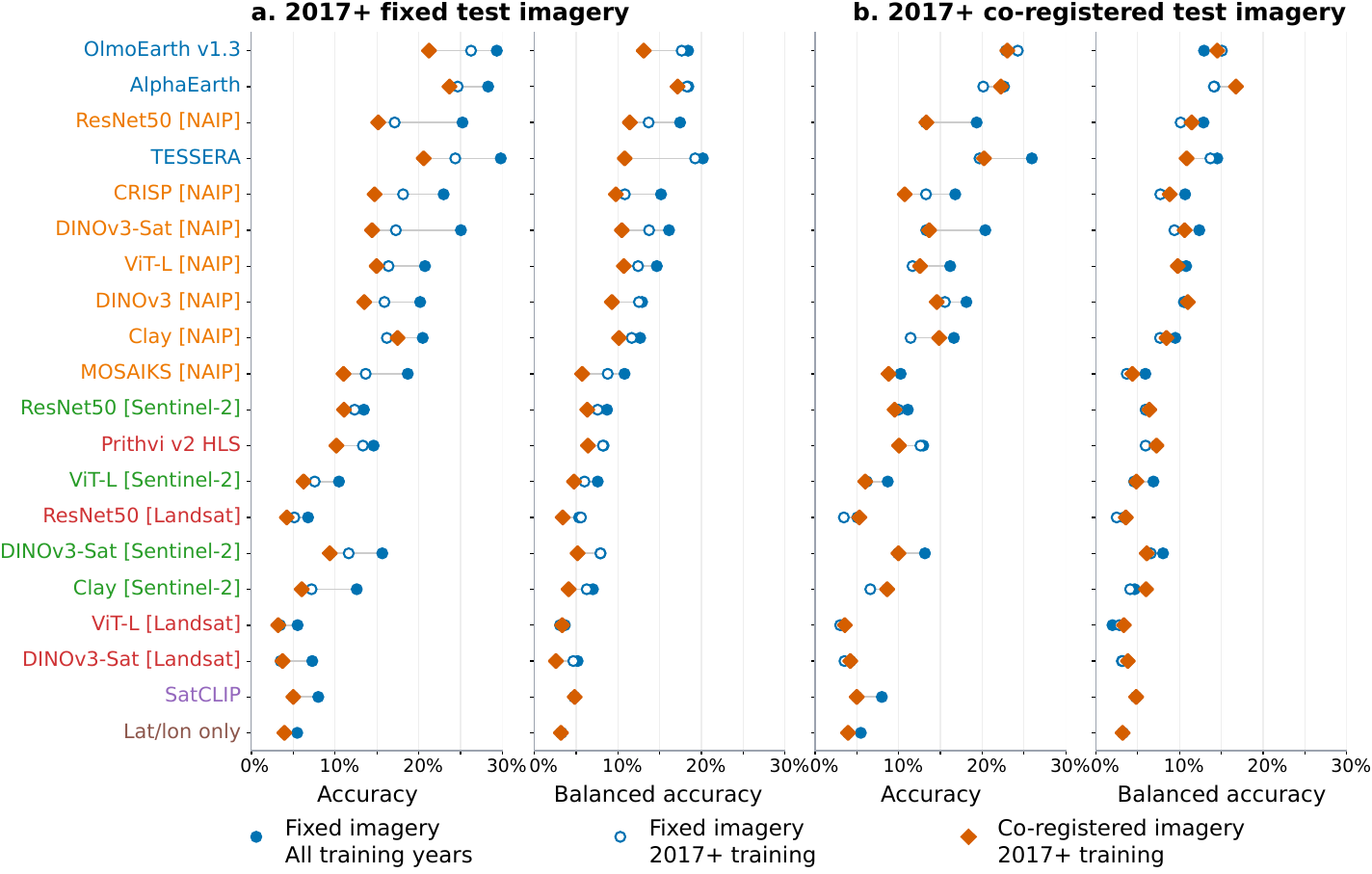}
    \caption{\textbf{GeoFMs predict vegetation alliance better with more training data, even with co-registration.} Fitting probes with all historical surveys generally leads to better accuracy and balanced accuracy performance (filled circle) when evaluating with \textbf{a. 2017+ fixed} test surveys. For \textbf{b. 2017+ co-registered} test surveys, using all training data with fixed imagery (filled circle) has a higher accuracy than using in-domain temporally co-registered surveys (orange diamond).}
    \label{fig:coregistered}
\end{figure}

In Fig.~\ref{fig:coregistered} using all the historical surveys aligned at a fixed date (filled circle) gave the highest accuracy when testing with fixed imagery (\textbf{a.} 2017+ fixed). This is consistent with trends in Fig. \ref{fig:expert}b that more training surveys produces better vegetation classification models. When testing with co-registered imagery (\textbf{b.} 2017+ co-registered), the best model varies across models with the models trained on all historical surveys being the best for the majority of models. For balanced accuracy, there appears to be little difference in using fewer temporally co-registered training surveys (orange diamond) vs. more temporally fixed training surveys (filled blue). These findings imply that using fixed imagery data generally leads to better performance, so we do so for all subsequent analyses.
We include SatCLIP and Lat/Lon baselines in Figure \ref{fig:coregistered} to show variation between the larger and smaller training sets, since they do not consider temporal information in the modeling process. We see that these models perform the same using both training sets when considering balanced accuracy, and are better when using more data with accuracy.

\subsubsection{Does co-registration help when testing with co-registered data?}
\label{sec:coreg2results}

\begin{figure}[h]
    \centering
    \includegraphics[width=0.95\linewidth]{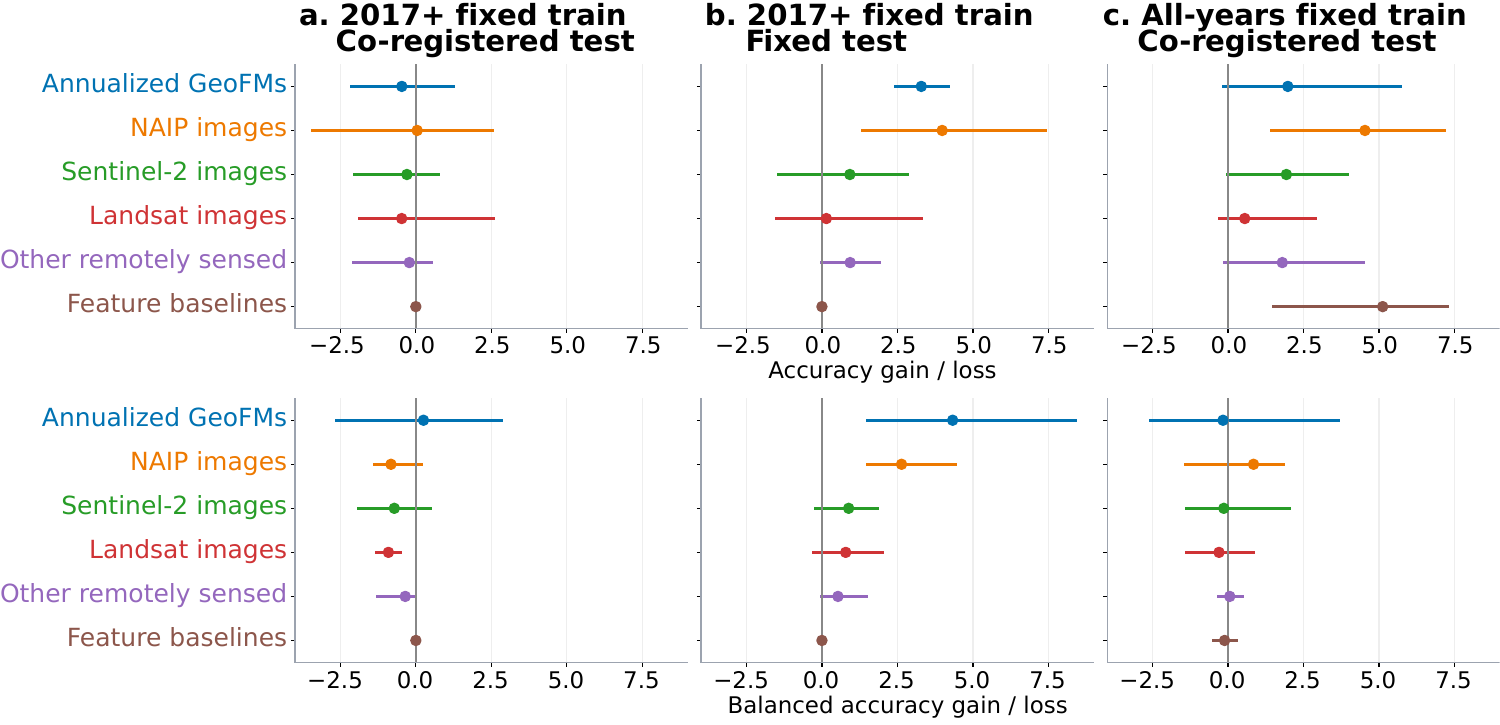}
    \caption{\textbf{Co-registration effects vary across model families and evaluation metrics.} Changes are relative to training and testing with 2017+ co-registered data, pooling both test partitions. In \textbf{a.}, using 2017+ fixed training imagery with co-registered test imagery produces group-mean changes smaller than one percentage point in both metrics. In \textbf{b.}, using fixed imagery for both training and testing improves mean accuracy and balanced accuracy most for annualized geoFMs and NAIP image models. In \textbf{c.}, training with all historical surveys and fixed imagery increases mean accuracy in every model family, while group-mean balanced accuracy changes are smaller and individual models show both gains and losses.}
    \label{fig:coregistered2}
\end{figure}

With co-registered test imagery, changing the 2017+ training imagery from co-registered to fixed produces small group-mean differences (Fig.~\ref{fig:coregistered2}a). Balanced accuracy changes by +0.25 percentage points for annualized geoFMs, -0.82 for NAIP image models, -0.71 for Sentinel-2 models, and -0.91 for Landsat models. Using fixed imagery for both training and testing yields larger improvements for annualized geoFMs and NAIP image models (Fig.~\ref{fig:coregistered2}b). Finally, using all historical training surveys with fixed imagery increases mean accuracy in every model family when testing on co-registered imagery, but does not consistently improve balanced accuracy (Fig.~\ref{fig:coregistered2}c). For example, AlphaEarth balanced accuracy decreases by 2.57 percentage points. These results support using the larger historical training set to improve overall accuracy on average, while showing that the benefits depend on the model and evaluation metric.

\subsubsection{Does stratification versus accuracy assessments make a difference?}
\label{sec:stratvsaa}

\begin{figure}[h]
    \centering
    \includegraphics[width=0.995\linewidth]{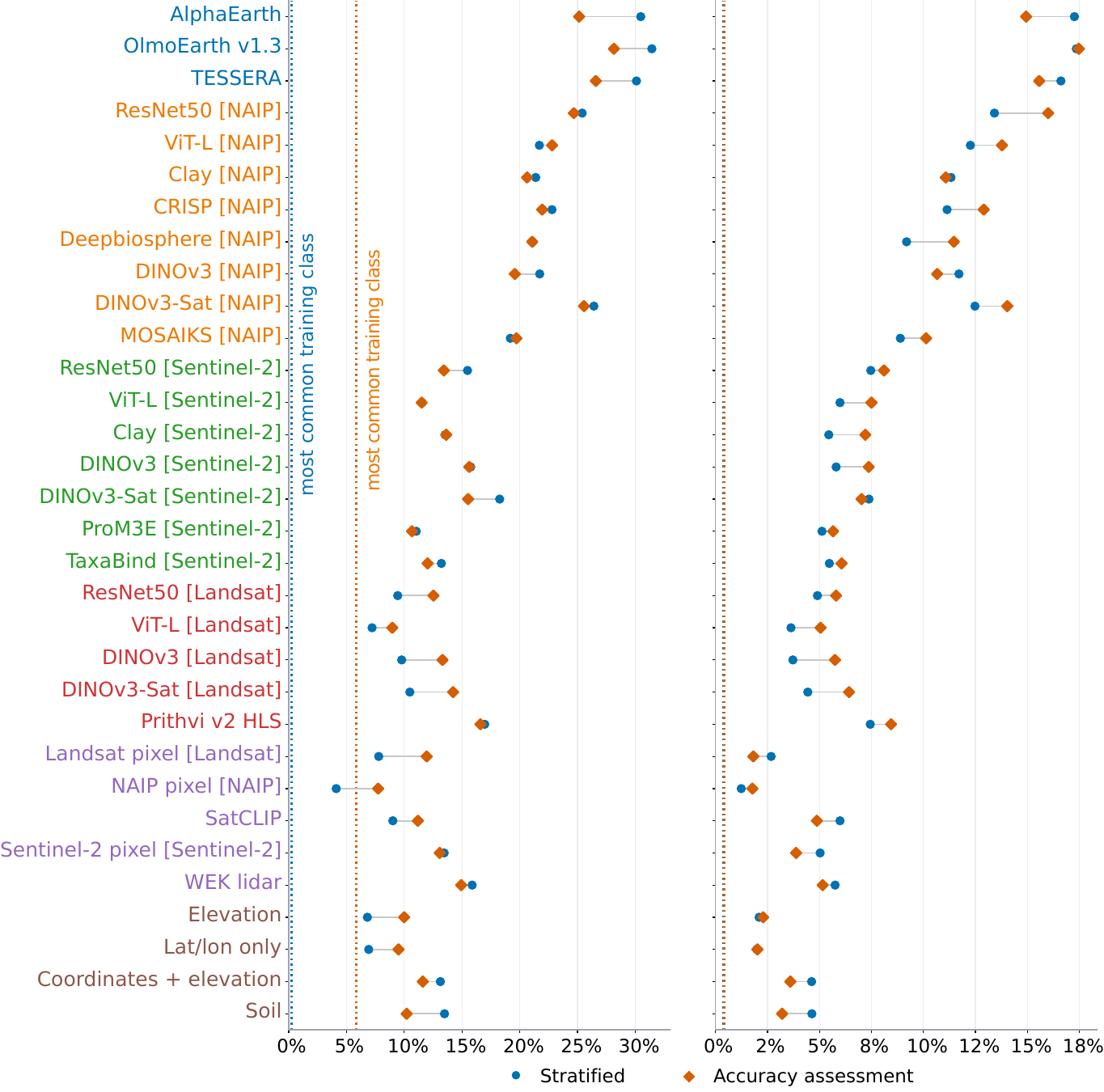}
    \caption{\textbf{GeoFM performance is similar across test splitting strategies.}}
    \label{fig:stratvsaa}
\end{figure}

Model performance is broadly similar between the spatially stratified and accuracy assessment test partitions (Fig.\mbox{~\ref{fig:stratvsaa}}). Across the 32 geoFM and remote sensing imagery combinations and baselines we tested, accuracy only differed by 1.9\% and balanced accuracy on 1.2\% on average between the two test partitions. Overall model rankings remain strongly correlated (Spearman's $\rho$ for accuracy = 0.94, balanced accuracy = 0.94), suggesting that the major performance trends captured by one test partition are also captured by the other.

\subsubsection{Does probe choice affect classifier performance?}
\label{sec:classifier}

\begin{figure}[h]
    \centering
    \includegraphics[width=0.95\linewidth]{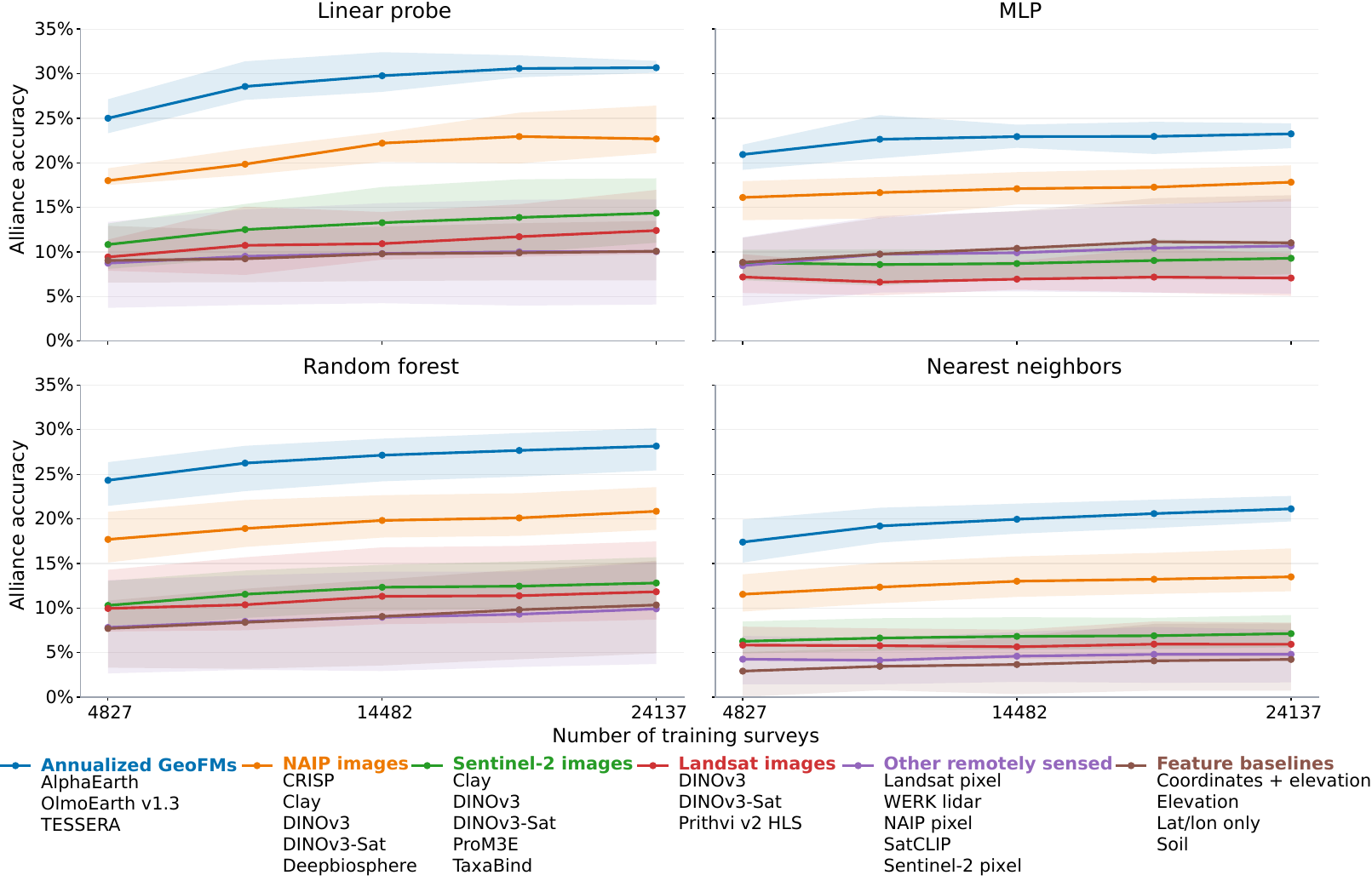}
    \caption{\textbf{Downstream classifier strategy changes absolute but not relative performance between geoFMs.} Random forest classifier shows similar accuracy to a linear probe, while MLP and nearest neighbors imputation are overall lower accuracy. Annualized geoFMs and NAIP image models remain the top two categories across classifiers.}
    \label{fig:probeablation}
\end{figure}

We compared accuracy for a subset of geoFMs across four downstream classification strategies in  Fig. \ref{fig:probeablation}: fitting a linear probe as reported in the rest of the manuscript, a multilayer perceptron (MLP), a random forest, and  imputing vegetation alliance using nearest neighbors. Relative accuracy between model groupings changed little across probe types. Random forest had similar performance to a linear probe, while MLP had lower accuracy, and nearest neighbor imputation even lower. 

\subsubsection{How do draft vs. published expert maps compare to geoFM performance?} \label{sec:draftvspub}

\begin{figure}[h]
    \centering
    \includegraphics[width=0.995\linewidth]{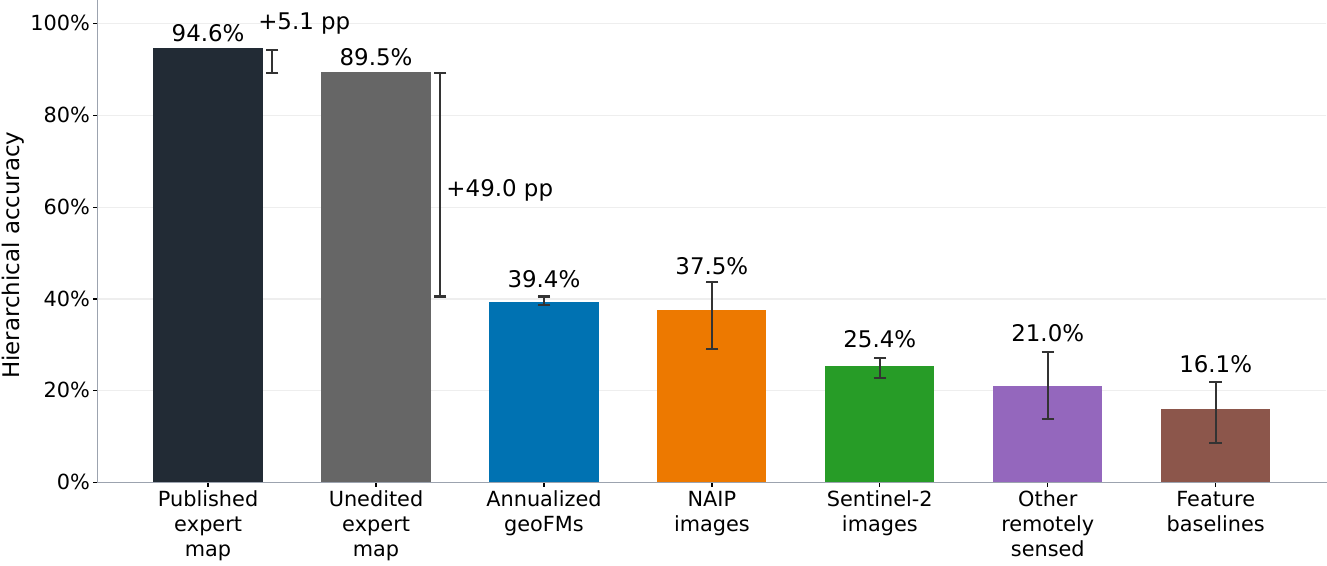}
    \caption{\textbf{Unedited expert vegetation maps are much closer in accuracy to published expert maps than the next-best geoFM embeddings.} For the Southern Sierra Nevada Foothills vegetation mapping project~\citep{reyes2022vegetation}, we compare unedited versus published expert vegetation map accuracy to our suite of evaluated models.}
    
    \label{fig:expert-draft-published}
\end{figure}

As part of VegCAMP's standardized vegetation mapping workflow, after expert maps are created and accuracy assessment data collected, the maps' accuracy are tested against the accuracy assessment data. In the case that an expert map exhibits certain systematic errors, the mapping team will occasionally manually edit the map  using the collected accuracy assessment data to correctly relabel alliances. While the preliminary map accuracies pre-edits are not systematically published by VegCAMP, for the Southern Sierra Nevada Foothills vegetation mapping project, the final map report~\citep{reyes2022vegetation} lists the pre-edit map hierarchical accuracy, which we use to compare to the final released expert vegetation map accuracy in Fig. \ref{fig:expert-draft-published}. The manual map editing resulted in an expert map accuracy increase of only 5.1\%, a marginal difference compared to the 50.1\% gap between the unedited expert map and the best average geoFM grouping. Although expert maps may incorporate information from accuracy assessment surveys (i.e. our test locations), not all are modified to align with ground surveys; that is, there is still a residual error in the publicly released data, which we report here and in the main text. This discrepancy may be a result of operational or economic constraints, and we also stress that the unaudited polygons in the survey still carry some classification uncertainty which we assume is of a similar magnitude to the result of the accuracy assessment.

\subsubsection{How does geoFM performance scale with number of training surveys?} \label{sec:vegscalinglaws}

\begin{figure}[h]
    \centering
    \includegraphics[width=0.99\linewidth]{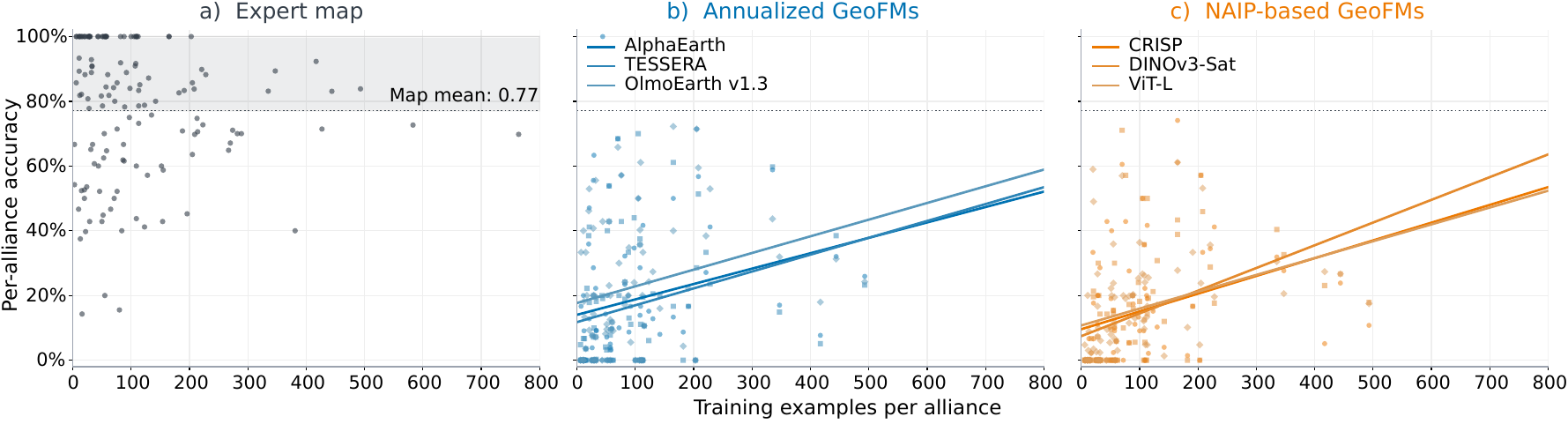}
    \caption{\textbf{GeoFM performance can scale to expert map performance, but only with far many more examples per-alliance.} \textbf{a.} Per-alliance accuracy for alliances with $\geq5$ accuracy assessment surveys falling within alliance-resolvable expert-map polygons. To ensure alliances are resolvable from remotely-sensed imagery, for \textbf{b.} time series and \textbf{c.} NAIP-based geoFMs we only consider geoFM performances for alliances above the expert map average alliance accuracy (accuracy = 0.771, shaded region of expert map). Extrapolating linearly, on average per-alliance annualized geoFMs would need 1,242 and NAIP image models 1,149 examples to reach the average expert map alliance classification performance.}

    \label{fig:alliance-scaling-laws}
\end{figure}

Comparing accuracy for alliances with good test set coverage ($\geq5$ test surveys) and that are possible to predict from remotely sensed imagery (expert map alliance accuracy $\geq77.1\%$), in Fig. \ref{fig:alliance-scaling-laws} we see that even for alliances that are easily classified by expert maps, geoFMs still struggle ($\sim19.3\%$ on average for annualized geoFMs, $\sim14.9\%$ on average for NAIP image models). GeoFMs do show a strong positive relationship between number of training surveys and accuracy, suggesting more ground survey data collection effort would result in better geoFM vegetation classification performance. However, given that in aggregate collecting these vegetation surveys costs roughly \$1,000 per-survey~\citep{ratchfordHistoricInvestmentSurvey2026}, collecting $\sim$1,000 surveys for 300+ vegetation alliances would cost upwards of USD \$300 million. 

\subsubsection{Does crosswalking coarser vegetation categories affect performance?} \label{sec:crosswalking}

\begin{figure}[h]
    \centering
    \includegraphics[width=0.995\linewidth]{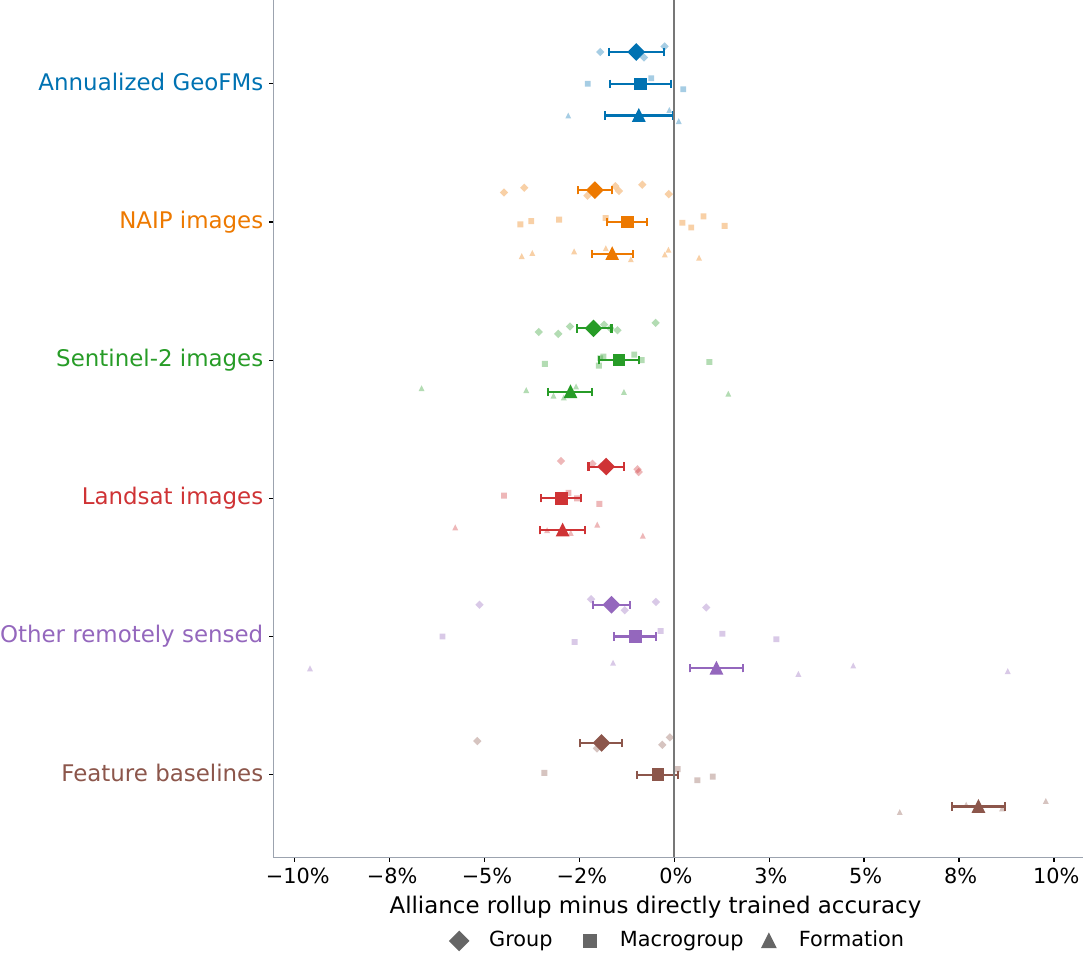}
    \caption{\textbf{Accuracy differences for higher vegetation classes using alliance-trained and crosswalked versus direct coarse class training is minimal.} 
    Crosswalking alliance predictions to coarser categories incurs a small accuracy disadvantage compared with directly training probes for those categories. Direct training provides modest accuracy gains for NAIP, Sentinel-2, and Landsat models, while annualized geoFMs remain the most accurate model family on average at these hierarchy levels (Fig.~\ref{fig:hierarchy})..
    }
    \label{fig:crosswalk}
\end{figure}

Given the hierarchical nature of vegetation classification, for coarser levels of the hierarchy like group, macrogroup, and formation, classifiers can either be fit to directly predict those labels, or crosswalked from finer-scale vegetation type classifiers, e.g. alliance probes. Comparing crosswalked versus directly-trained vegetation classification accuracy across three levels of the hierarchy, in Fig. \ref{fig:crosswalk} we see that, in most cases, performance at higher levels of the hierarchy can be confidently evaluated using a single trained probe for alliance-level prediction, likely with a marginal performance drop.

\subsubsection{Can geoFMs accurately predict land use at \VegBench surveys?} \label{sec:lulc}

\begin{figure}[h]
    \centering
    \includegraphics[width=0.95\linewidth]{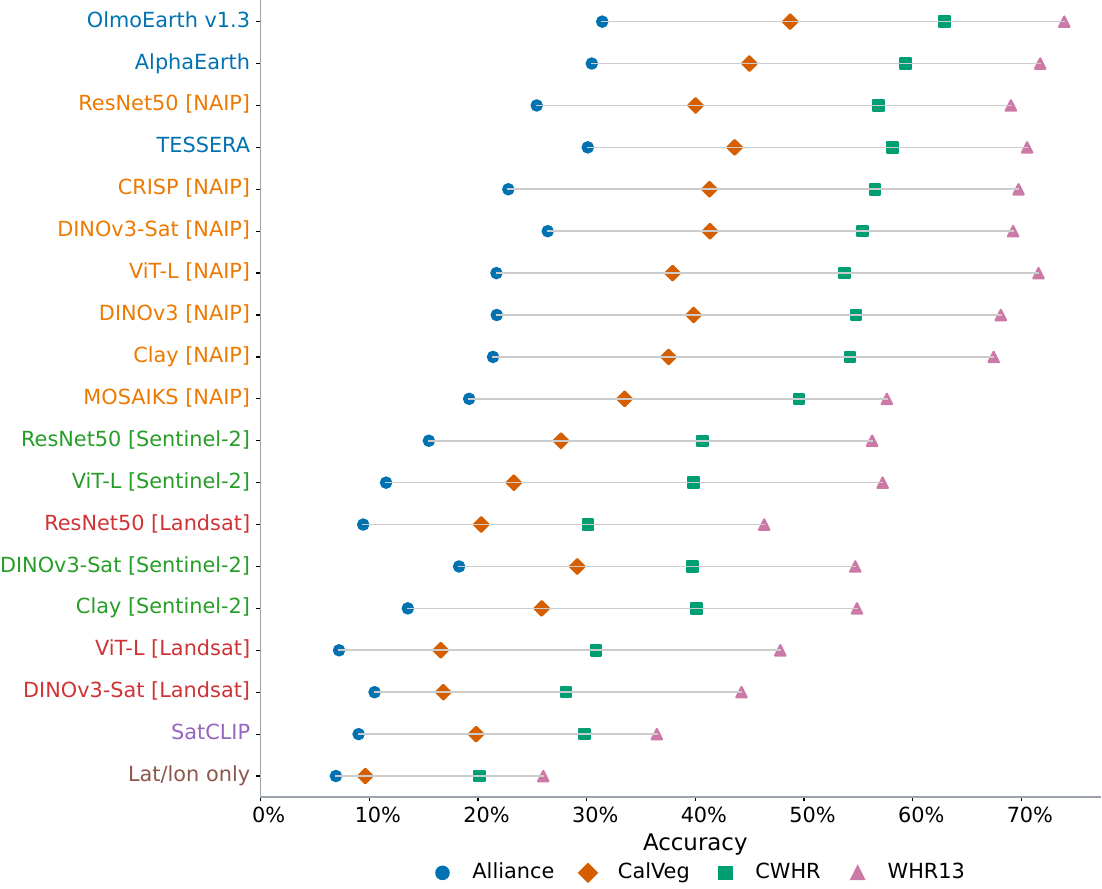}
    \caption{\textbf{GeoFM embedding accuracy for predicting land use \& land cover classes at \VegBench test survey sites is on par with other geospatial benchmarks.} For remote sensing-resolvable vegetation categories (CalVeg), coarse California habitat categories (CWHR), and standard land use categories (WHR13), geoFM accuracy is significantly higher across the board predicting these coarser classes than alliance class prediction. Performance patterns also largely hold across models, with better-performing geoFMs for vegetation alliance prediction also performing better for land use categorization.}

    \label{fig:othertargets}
\end{figure}

To enable direct comparison of \VegBench surveys to standard geospatial benchmarks, we also evaluate test accuracy for remote sensing-resolvable vegetation categories (CalVeg), coarse California habitat categories (CWHR), and standard land use categories (WHR13) in Fig. \ref{fig:othertargets}. Broadly speaking, as the number of categories decreases, geoFM accuracy increases, recapitulating trends seen across the vegetation hierarchy (Fig. \ref{fig:hierarchy}). Relative performance differences between geoFMs also largely hold across class prediction targets. 
Accuracy for prediction targets like WHR13 that are closest to standard land use / land cover geospatial benchmark classification tasks like GLaNCE are highly similar to existing datasets (e.g. AlphaEarth \citep{brown2025alphaearth} GLaNCE balanced accuracy = 0.68 vs. \VegBench WHR13 balanced accuracy of 0.61). 

\subsubsection{Are model rankings robust to metric choice and rare alliances?}
\label{app:macro-f1}
Unlike balanced accuracy, macro-F1 also penalizes false positives (Fig.~\mbox{\ref{fig:hierarchy-f1}}). On the stratified test set, ranking the 32 geoFM--remote sensing combinations by macro-F1 gives nearly the same order as ranking them by balanced accuracy at every hierarchy level (Spearman $\rho = 0.96$--$0.99$). Both balanced accuracy and macro-F1 end up reporting the same best geoFM as OlmoEarth v1.3, and order model groups into the same relative ranking. Rankings are also robust to rare alliances. Of the 305 alliances present in both training and test data, 51 have fewer than 10 training surveys (about 2.5\% of evaluated test surveys). 

\subsubsection{Does accuracy depend on distance to training data?}
\label{app:distance}
\begin{figure}[h]
  \centering
  \includegraphics[width=\linewidth]{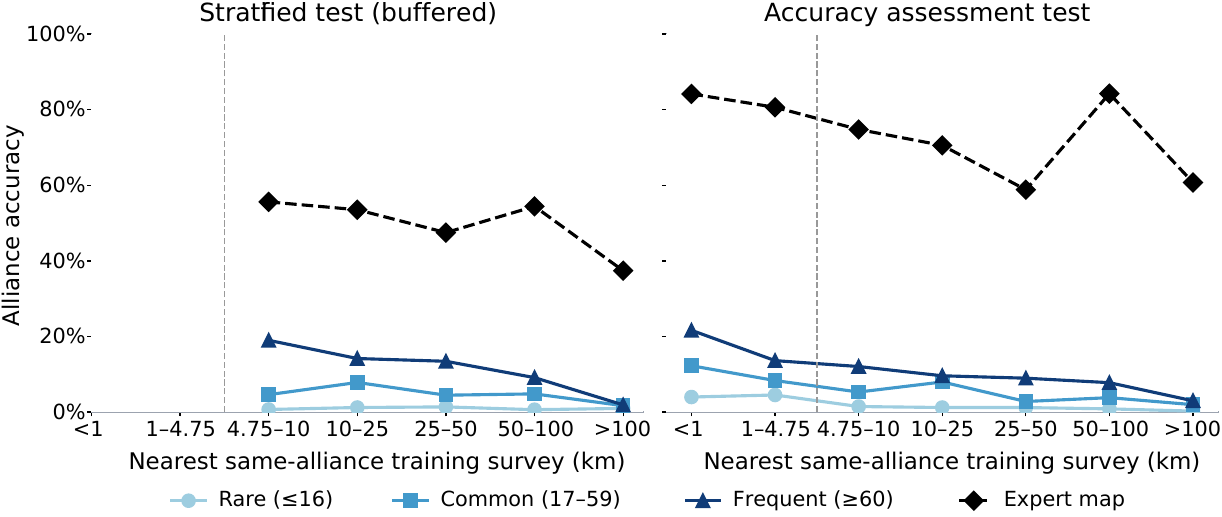}
  \caption{\textbf{Expert maps remain more accurate across distances from training data.} Alliance accuracy versus distance to the nearest same-alliance training survey, on the stratified (left) and accuracy assessment (right) test sets, restricted to surveys with resolved expert map labels. Colored lines show mean performance over 32 model configurations, with alliances grouped by number of training surveys. The dashed black line shows expert-map accuracy.}
  \label{fig:dist-acc}
\end{figure}

To test whether geoFMs perform differently on test surveys far away from training surveys of that same alliance compared to test surveys with nearby training surveys, we compare each test survey's accuracy to its distance from the nearest training survey of the same alliance, averaged across alliances for test surveys with a resolved expert map label~(Fig.~\mbox{\ref{fig:dist-acc}}). On the stratified test set, across the 32 geoFM and remote sensing combinations we considered, accuracy does decline with distance to the next-closest survey of that alliance type, dropping on average 3.7 pp beyond 25~km. The decline is largest for common alliances (triangle) and smallest for rare alliances (circle), which score near zero even for test surveys of rare alliances close to training surveys. 
Interestingly, 10.0\% of these stratified test surveys only have training surveys for that alliance coming from a different vegetation project. On average, accuracy across alliances for these surveys  is just 2.8 pp lower on average (4.8\% vs.~7.6\%) compared to all spatially stratified test surveys.
Expert maps have substantially higher accuracy at all distance ranges. On the mapped stratified test subset, mean per-alliance accuracy decreases from 52.4\% below 25~km to 46.4\% at or beyond 25~km for expert maps, compared with 10.3\% to 6.6\% for the evaluated models. Thus, expert maps show a larger absolute decrease (6.0 versus 3.7 percentage points), but a smaller proportional decrease (approximately 11.5\% versus 36\%). Accuracy assessment surveys show a broadly similar pattern. Among accuracy assessment surveys with resolved expert map labels, 28.4\% lie within 4.75~km of a training survey of the same alliance.

\end{document}